\pdfoutput=1
\documentclass{article}
\usepackage{iclr2027_conference,times}
\iclrfinalcopy
\usepackage{microtype}

\usepackage{amsmath,amsfonts,bm}

\def\eqref#1{equation~\ref{#1}}

\def\plaineqref#1{\ref{#1}}

\def\1{\bm{1}}

\DeclareMathAlphabet{\mathsfit}{\encodingdefault}{\sfdefault}{m}{sl}
\SetMathAlphabet{\mathsfit}{bold}{\encodingdefault}{\sfdefault}{bx}{n}

 \usepackage{xcolor}
\usepackage[colorlinks=true, linkcolor=blue, citecolor=blue, urlcolor=blue]{hyperref}
\definecolor{mydarkblue}{rgb}{0,0.4,0.8}
\definecolor{mylightblue}{rgb}{0.5,0.75,1}
\definecolor{NavyBlue}{HTML}{000080}
\hypersetup{
    colorlinks=true,
    linkcolor=mydarkblue,
    citecolor=mydarkblue,
    filecolor=magenta,
    urlcolor=mydarkblue,
}
\usepackage{url}
\usepackage{booktabs}
\usepackage{colortbl}
\usepackage{multirow}
\usepackage{graphicx}
\usepackage{amsmath,amssymb}
\usepackage{enumitem}
\usepackage{float}
\definecolor{gaincol}{RGB}{0,116,104}
\definecolor{losscol}{RGB}{186,32,46}
\newcommand{\gup}[1]{\,\textsubscript{\textcolor{gaincol}{$\uparrow$#1}}}
\newcommand{\gdn}[1]{\,\textsubscript{\textcolor{losscol}{$\downarrow$#1}}}
\newcommand{\gzero}{\,\textsubscript{\textcolor{black!45}{$\pm$0.0}}}
\definecolor{indigocol}{RGB}{66,82,175}
\definecolor{ambercol}{RGB}{214,126,28}
\definecolor{plumcol}{RGB}{132,74,160}
\newcommand{\hcellc}[3]{\cellcolor{#1!#2}#3}


\newcommand{\predarm}{Pred}%
\newcommand{\gtok}{\texttt{<G>}}

\renewcommand{\arraystretch}{0.9}
\makeatletter
\g@addto@macro\normalsize{%
  \setlength{\abovedisplayskip}{2pt plus 1pt}\setlength{\belowdisplayskip}{2pt plus 1pt}%
  \setlength{\abovedisplayshortskip}{0pt plus 1pt}\setlength{\belowdisplayshortskip}{1pt plus 1pt}}
\makeatother

\title{Prediction Can Benefit Understanding: Visual Prediction as Complementary Supervision for Video LLMs}

\author{Haoyu Wang\textsuperscript{1*\ddag} \quad Xiannan Li\textsuperscript{2*\ddag} \quad Liuyang Bian\textsuperscript{3*} \quad Zitong Zheng\textsuperscript{4\ddag} \quad Ruiyang Huang\textsuperscript{4} \\
\textbf{Fan Wang\textsuperscript{1\dag} \quad Yafei Wen\textsuperscript{3} \quad Xiaoxin Chen\textsuperscript{3\dag} \quad Xiaoying Tang\textsuperscript{1\dag}} \\[3pt]
\textsuperscript{1}The Chinese University of Hong Kong, Shenzhen \quad \textsuperscript{2}Jinan University \\
\textsuperscript{3}vivo AI Lab \quad \textsuperscript{4}Peking University}

\hypersetup{pdftitle={Prediction Can Benefit Understanding: Visual Prediction as Complementary Supervision for Video LLMs}, pdfauthor={Haoyu Wang, Xiannan Li, Liuyang Bian, Zitong Zheng, Ruiyang Huang, Fan Wang, Yafei Wen, Xiaoxin Chen, Xiaoying Tang}}
\begin{document}
\maketitle
\lhead{Preprint}
{\renewcommand{\thefootnote}{\fnsymbol{footnote}}\footnotetext[1]{Equal contribution.}\footnotetext[2]{Corresponding authors.}\footnotetext[3]{Work done during an internship at vivo AI Lab.}}

\begin{abstract}
Learning to predict visual content that is not observed is a powerful source of self-supervision, yielding strong video representations. Video large language models (video LLMs), however, are trained almost entirely with language supervision; in the standard recipe, the video serves only as input and is never itself predicted. Prior work has unified visual generation and understanding in single models, yet whether such a visual prediction objective benefits understanding has not been systematically reported. In this work, we systematically investigate how visual prediction and understanding interact within a video LLM, asking whether visual prediction improves understanding. During model training, we remove a segment from a video and train the model to predict the visual features of that segment from the rest of the video and a description of the segment. A counterpart trained on the same data with language supervision alone serves as the control. At all three scales, from 0.8B to 4B, learning to predict improves every video understanding and temporal grounding benchmark we evaluate, with gains at 0.8B and 2B of up to 3.3 points on MVBench, 3.3 points on TempCompass and 3.4 points in mean grounding mIoU. Controlled ablations at multiple levels confirm that the gain is robust across design choices and data sources, and an analysis of the trained models shows how prediction benefits understanding. These results show that visual prediction can serve as a general supervision paradigm for video LLMs, complementing language with a signal drawn from the video itself.
\end{abstract}
\section{Introduction}
\label{sec:intro}

Learning to predict visual content that is not observed is one of the most powerful forms of self-supervision \citep{genie2024}. In self-supervised video representation learning, masked video modelling and joint-embedding prediction train models to predict masked or future video content, and the resulting representations support video understanding and anticipation \citep{videomae2022,assran2025vjepa2}. The same predictive knowledge can even drive decisions, letting agents plan by imagining the outcomes of their actions \citep{dreamerv3} and improving robot manipulation \citep{gr1_2024}. Visual prediction is thus a broadly useful training signal, and because its target is the video itself, it reaches visual content that no annotation describes.

\begin{figure}[t]
\centering
\includegraphics[width=\linewidth]{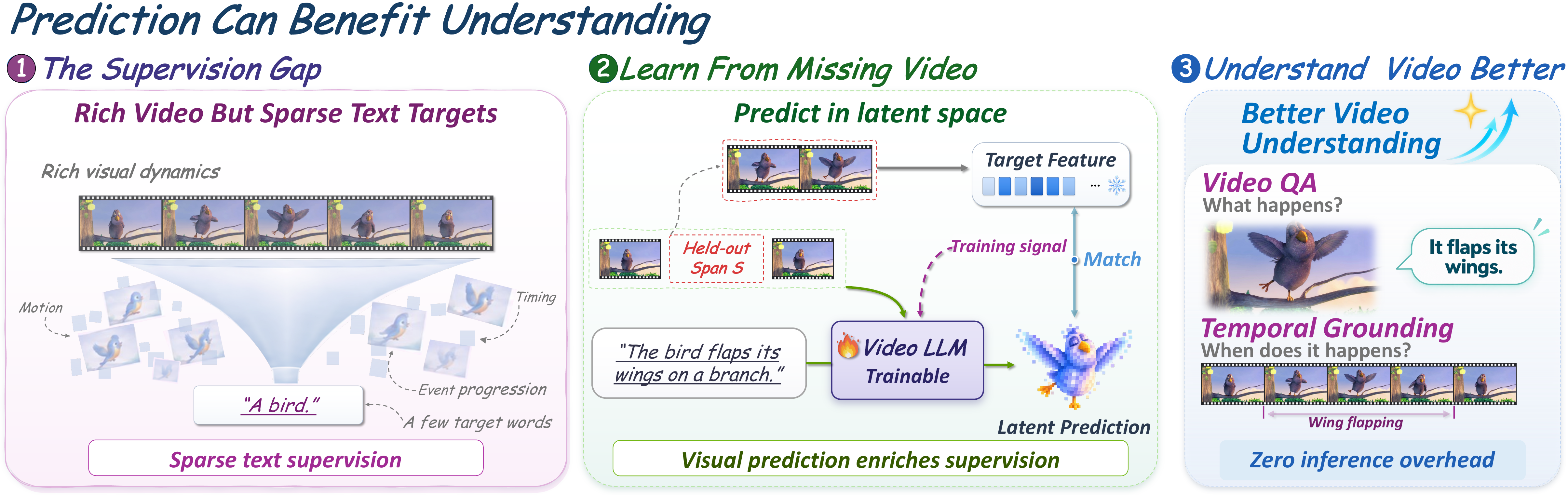}
\caption{\textbf{Prediction can benefit understanding.} Text targets cover only a few words of a rich video; predicting the latent features of a held-out span from the remaining video and its description adds a visual training signal that improves video question answering and temporal grounding at no inference cost.}
\label{fig:teaser}
\end{figure}

Video large language models (video LLMs) have advanced rapidly in video understanding \citep{qwen3vl2025,llavavideo2024}. Their training signal, however, is almost entirely linguistic. In the prevailing recipe, from multimodal pre-training to post-training, the loss is computed on text tokens only, and the video enters solely as context for predicting a textual response \citep{internvl3_2025,ross2024}. Visual processing is therefore supervised only indirectly, through the text. Evaluations have also found that video LLMs perceive temporal change poorly \citep{tempcompass2024} and trail humans by a wide margin on fine-grained temporal questions \citep{temporalbench2024}, which suggests that this language-only training paradigm still leaves considerable room for improvement.

Whether visual prediction can improve understanding has not been studied sufficiently. Unified models already perform visual understanding and generation within one network, for images and increasingly for video \citep{showo2025,bagel2025,vilau2025}, and other works add feature-reconstruction or prediction objectives during training \citep{ross2024,cambrians2025,ivt2026}, including objectives on intermediate visual features \citep{pre2026} and masked video modelling in video LLMs \citep{stllm2024}. These works show that one model can be trained to acquire both abilities, but how the two abilities relate to and influence each other has not been examined systematically. For video LLMs, whether a visual prediction objective improves understanding is therefore an important question that calls for systematic study.

In this paper, we systematically study whether visual prediction improves understanding in video LLMs. The study spans three model scales and covers both general video question answering and temporal grounding, comparing each model with a language-only counterpart trained on the same data. \textbf{Our central finding is that prediction can benefit understanding.} Supplementing training with a visual prediction loss improves video understanding for models of every size we study; at 0.8B and 2B it raises MVBench by up to 3.3 points and TempCompass by up to 3.3 points, while temporal grounding improves by up to 3.4 points in mean mIoU. Our models also match or surpass published video LLMs built on larger backbones, often more than twice our size, and further tuned with specialised post-training. Visual prediction thus complements language as a source of supervision for video LLMs. The objective is text-conditioned prediction in the latent space of the visual encoder, and Section~\ref{sec:why} analyses where its gain comes from.

Our contributions are threefold. \textbf{(i)} To our knowledge, we present the first systematic study of whether visual prediction improves understanding in video LLMs, with controlled comparisons across model scales on both general understanding and temporal grounding. \textbf{(ii)} We propose a training paradigm that turns general video--language data into a visual prediction objective, so that one model learns from language targets and visual targets at once. \textbf{(iii)} The paradigm adds no module to the model and leaves inference unchanged, and ablations at multiple levels demonstrate its effectiveness; an analysis of the trained models explains how visual prediction benefits understanding. More broadly, these results point to visual prediction as a general supervision paradigm for video LLMs, one that draws its signal from the video itself as well as from the text written about it.
\section{Preliminaries}
\label{sec:prelim}

A video--language example consists of a video $V$ and text $y$ about it, such as a question with its answer, a caption, or a description of an event with the span it occupies. A frozen visual encoder maps $V$ to visual tokens $\mathbf{z}=f_v(V)$, and a causal language model $g_\theta$ processes the visual tokens followed by the text.

\paragraph{Language supervision.}
The text loss treats the video as context and the text as the prediction target,
\begin{equation}
\mathcal{L}_{\mathrm{CE}}=-\sum_{i}\log g_\theta\big(y_i \,\big|\, \mathbf{z},\, y_{<i}\big),
\label{eq:ce}
\end{equation}
summed over the target positions. The visual tokens receive gradient only through the words they help predict.

\paragraph{Visual prediction supervision.}
Visual predictive learning instead hides a part $\mathcal{S}$ of the visual input and predicts its representation from the available context $c$,
\begin{equation}
\mathcal{L}_{\mathrm{pred}}=\ell\big(\,\hat{\mathbf{z}}_{\mathcal{S}}(c;\theta),\; \mathrm{sg}(\mathbf{z}_{\mathcal{S}})\big),
\label{eq:pred}
\end{equation}
where $\mathbf{z}_{\mathcal{S}}$ are the frozen features of the hidden part, $\ell$ a regression loss and $\mathrm{sg}$ a stop-gradient.
\section{Temporal-Span Latent Prediction}
\label{sec:method}

\begin{figure}[t]
\centering
\includegraphics[width=\linewidth]{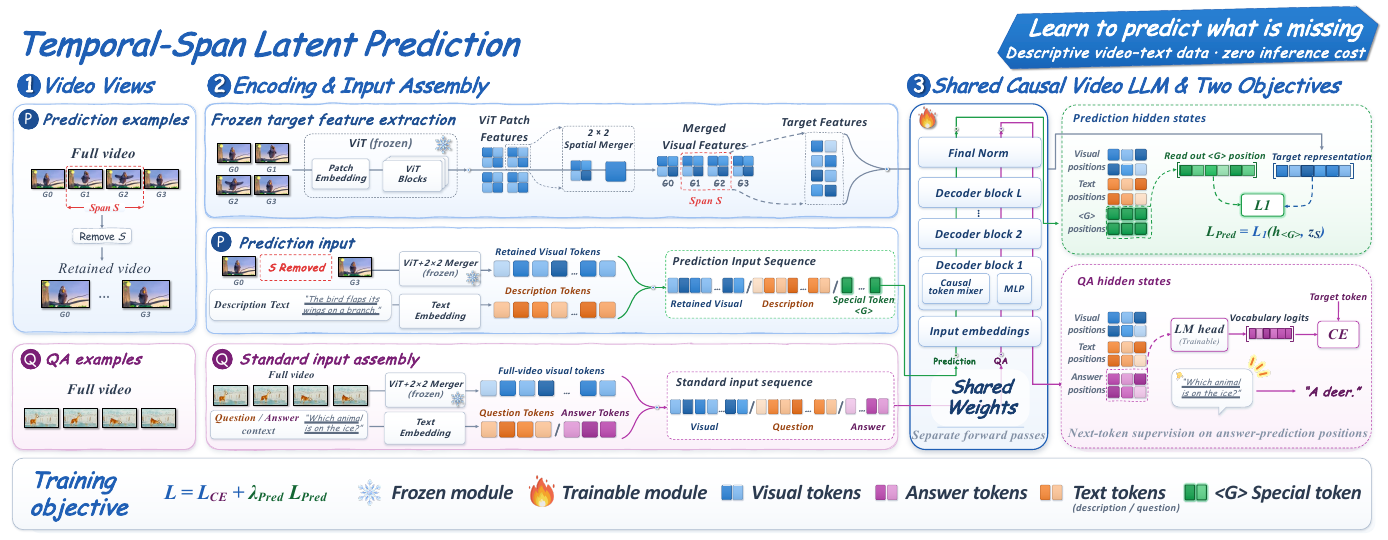}
\caption{\textbf{Temporal-span latent prediction.} The same LLM is trained with cross-entropy on question answering and, on prediction examples, predicts the frozen-encoder features of a removed span $\mathcal{S}$ at special tokens \gtok{}, one per missing visual token, read out at half depth.}
\label{fig:framework}
\end{figure}

Language supervision trains the model to predict the next text token (Equation~\plaineqref{eq:ce}). We pair it with a visual counterpart, a continuous temporal-span visual latent prediction objective in which the model predicts the latent representation of a removed span of the video from the rest of the video and the language that describes it (Figure~\ref{fig:framework}). Where masked modelling reconstructs discrete visual tokens or random patches, the unit of prediction here is a continuous span of the video, and the objective is used only during training.

\subsection{Video representation and temporal groups}
\label{sec:arch}
We keep the video encoding of the backbone. The frozen visual encoder and merger map the video to visual tokens in the hidden space of the LLM, of dimension $d$, organised into temporal groups $G_t$ that each cover a short interval of the video, and we write $\mathbf{z}_t$ for the tokens of $G_t$. Groups are the temporal unit of prediction, so a target span $\mathcal{S}$ is a contiguous set of groups, and $M$ denotes the number of visual tokens it contains.

\subsection{Training examples and input construction}
\label{sec:views}
Both kinds of training example pass through the same model with different inputs. Language-supervised examples keep their usual format and contribute only the text loss of Equation~\plaineqref{eq:ce}, so the descriptions also remain language targets as in the baseline. A prediction example provides a description $q$ and the span $\mathcal{S}$ it refers to. The content of $\mathcal{S}$ is removed before visual encoding, and the input to the LLM is
\begin{equation}
[\,\mathbf{z}_t\,]_{G_t\notin\mathcal{S}}\;\;q\;\;\gtok_{1}\cdots\gtok_{M},
\label{eq:seqg}
\end{equation}
with $M$ prediction tokens appended after the description. The prediction tokens share one learnable embedding and are placed at the positions of the missing visual tokens, so that $\gtok_{m}$ stands for the $m$-th of them. The description need not come from temporal grounding annotations; a caption of the video can take its place, with the span to remove sampled at random (Section~\ref{sec:rq5}).

\subsection{Prediction, target and loss}
\label{sec:lgrd}
\paragraph{Prediction.}
We read the hidden states of the $M$ prediction tokens from a hidden layer of the LLM, $\mathbf{H}_{\gtok}=[\mathbf{h}_1,\dots,\mathbf{h}_M]\in\mathbb{R}^{M\times d}$, where $\mathbf{h}_m$ is the prediction of the $m$-th missing visual token. The prediction is read directly from the LLM, with no prediction head.

\paragraph{Target.}
The target comes from the model's own frozen visual modules. We encode the complete video with the frozen encoder and merger, take the tokens of $\mathcal{S}$ and order them as the prediction tokens are ordered, which gives $\mathbf{Z}_{\mathcal{S}}=[\mathbf{z}_1,\dots,\mathbf{z}_M]\in\mathbb{R}^{M\times d}$ in one-to-one correspondence with $\mathbf{H}_{\gtok}$. Because the encoder attends only within a temporal group and $\mathcal{S}$ is removed before encoding, no information passes between the target and the retained input (Appendix~\ref{app:noleak}).

\paragraph{Loss.}
Predictions and targets are each normalised with layer normalisation over the feature dimension, and the loss is their $\ell_1$ distance averaged over tokens and dimensions,
\begin{equation}
\mathcal{L}_{\mathrm{pred}}=\frac{1}{Md}\sum_{m=1}^{M}\big\|\mathrm{LN}(\mathbf{h}_m)-\mathrm{LN}\big(\mathrm{sg}(\mathbf{z}_m)\big)\big\|_1 ,
\label{eq:lgrd}
\end{equation}
which instantiates Equation~\plaineqref{eq:pred}. Minimising $\mathcal{L}_{\mathrm{pred}}$ asks the model to infer the visual content of the missing span from its temporal context and its description; the objective is designed to ground the shared representation in what the video shows, and Section~\ref{sec:why} analyses where its gain comes from. The text loss reaches the visual tokens only through the words of the target, whereas this objective supervises the visual content directly, including what the text leaves unsaid. Because the span is removed before the LLM sees the video, the target is absent from the input and has to be predicted rather than reconstructed from visible tokens, as in feature prediction from video \citep{bardes2024vjepa}; this separates the objective from reconstructing the visual input \citep{ross2024,pre2026}.

\subsection{Joint training and inference}
\label{sec:calib}
Language-supervised examples contribute the cross-entropy $\mathcal{L}_{\mathrm{CE}}$, and prediction examples contribute $\mathcal{L}_{\mathrm{pred}}$. Both kinds are sampled in the same training run, and their gradients update the shared model under
\begin{equation}
\mathcal{L}=\mathcal{L}_{\mathrm{CE}}+\lambda_{\mathrm{pred}}\,\mathcal{L}_{\mathrm{pred}},
\label{eq:total}
\end{equation}
where $\lambda_{\mathrm{pred}}$ weights the prediction term; we set $\lambda_{\mathrm{pred}}=1$ from the ablation in Section~\ref{sec:rq3}. Each example takes its own forward pass, and prediction examples replace language-modelling examples within a batch, so the objective adds no forward passes. The visual encoder and the merger stay frozen throughout, and only the LLM and the embedding of the prediction token are updated. At inference no content is removed and no prediction token is added, so inference is unchanged.
\section{Experiments}
\label{sec:experiments}

We test whether visual latent prediction can act as supervision complementary to text generation and improve the video understanding of a video LLM. We train Qwen3.5 \citep{qwen35_2026} at 0.8B, 2B and 4B and evaluate general video understanding and temporal grounding. The main comparison pairs Base+SFT+\predarm{} with Base+SFT at each scale. All ablations are run at 0.8B. The experiments address five questions. \textbf{RQ1}: does learning to predict visual latents improve the video understanding of the model? \textbf{RQ2}: where does the gain come from? \textbf{RQ3}: where, and how strongly, should the visual prediction supervise? \textbf{RQ4}: what does the language in the prediction view contribute to the gain? \textbf{RQ5}: does visual latent prediction extend to ordinary video--text data?

\subsection{Setup}
\label{sec:setup}
\paragraph{Backbones and arms.} We train at three scales, Qwen3.5-0.8B, 2B and 4B, with the vision encoder and merger frozen and the LLM trainable. Each scale has four rows. The released \textbf{Base} and \textbf{Instruct} checkpoints, evaluated as they are, serve as reference points, and the other two rows are trained by us from the Base checkpoint with the same data, data order and schedule. \textbf{Base+SFT} uses cross-entropy only, and \textbf{Base+SFT+\predarm{}} adds $\mathcal{L}_{\mathrm{pred}}$ (Section~\ref{sec:method}). Both arms use the same global batch size of 128 and are evaluated at the same step, 9000, and hence after the same number of forward passes. Base+SFT+\predarm{} fills one quarter of each batch with prediction examples; Base+SFT fills these slots with language-modelling samples, so the baseline receives about one third more text-supervised passes. The comparison thus holds compute fixed and, if anything, favours the baseline. The objective can accompany any text loss; we study it in supervised fine-tuning (SFT) with learning rate $2\times10^{-6}$ and at most 128 frames (Appendices~\ref{app:cost} and~\ref{app:hparams}).

\paragraph{Evaluation.}
We evaluate video understanding on MVBench, TempCompass, NExT-QA and STAR \citep{mvbench2023,tempcompass2024,nextqa2021,star2021}, and temporal grounding on Charades-STA, YouCook2, ActivityNet-Captions, QVHighlights and HC-STVG-v2 \citep{charadessta2017,youcook2_2018,anetcaptions2017,qvhighlights2021,hcstvg2020}, using the TimeLens splits \citep{timelens2025} for Charades-STA, ActivityNet and QVHighlights. Grounding is reported as mIoU, with recall in Appendix~\ref{app:grounding}.

\subsection{RQ1: Does learning to predict visual latents improve video understanding?}
\label{sec:rq1}

\begin{table}[t]
\centering
\small
\caption{\textbf{Main results} (\%). Grey rows: released checkpoints; subscripts: difference to Base+SFT; \textsuperscript{\dag}: TimeLens split; Avg: mean of the five grounding benchmarks.}
\label{tab:main}
\resizebox{\linewidth}{!}{%
\begin{tabular}{lcccc|cccccc}
\toprule
& \multicolumn{4}{c|}{Video understanding} & \multicolumn{6}{c}{Temporal grounding (mIoU)} \\
\cmidrule(lr){2-5}\cmidrule(lr){6-11}
Model & MVBench & TempC. & NExT-QA & STAR & Charades\textsuperscript{\dag} & YouCook2 & ANet\textsuperscript{\dag} & QVH\textsuperscript{\dag} & HC-STVG & Avg \\
\midrule
\rowcolor{black!7}\multicolumn{11}{l}{\textbf{Qwen3.5-0.8B}}\\
{\color{black!60}Qwen3.5-0.8B-Base} & 50.7 & 60.2 & 62.1 & 51.7 & 25.3 & 30.2 & 27.6 & 41.0 & 19.7 & 28.7 \\
{\color{black!60}Qwen3.5-0.8B-Instruct} & \hcellc{indigocol}{11}{51.4} & \hcellc{indigocol}{11}{61.0} & \hcellc{indigocol}{11}{63.3} & \hcellc{indigocol}{11}{52.8} & \hcellc{indigocol}{11}{33.3} & \hcellc{indigocol}{11}{31.7} & \hcellc{indigocol}{11}{29.5} & \hcellc{indigocol}{11}{43.9} & \hcellc{indigocol}{11}{22.7} & \hcellc{indigocol}{11}{32.2} \\
Base $+$ SFT & \hcellc{indigocol}{23}{56.9} & \hcellc{indigocol}{23}{61.9} & \hcellc{indigocol}{23}{76.9} & \hcellc{indigocol}{23}{69.0} & \hcellc{indigocol}{23}{45.1} & \hcellc{indigocol}{23}{53.0} & \hcellc{indigocol}{23}{41.6} & \hcellc{indigocol}{23}{54.4} & \hcellc{indigocol}{23}{23.1} & \hcellc{indigocol}{23}{43.4} \\
Base $+$ SFT $+$ \predarm{} & \hcellc{indigocol}{34}{59.6\gup{2.7}} & \hcellc{indigocol}{34}{65.2\gup{3.3}} & \hcellc{indigocol}{34}{78.1\gup{1.2}} & \hcellc{indigocol}{34}{72.0\gup{3.0}} & \hcellc{indigocol}{34}{48.2\gup{3.1}} & \hcellc{indigocol}{34}{55.0\gup{2.0}} & \hcellc{indigocol}{34}{44.7\gup{3.1}} & \hcellc{indigocol}{34}{57.5\gup{3.1}} & \hcellc{indigocol}{34}{26.6\gup{3.5}} & \hcellc{indigocol}{34}{46.4\gup{3.0}} \\
\midrule
\rowcolor{black!7}\multicolumn{11}{l}{\textbf{Qwen3.5-2B}}\\
{\color{black!60}Qwen3.5-2B-Base} & 59.0 & 68.7 & \hcellc{gaincol}{11}{74.3} & 61.4 & 36.0 & 39.2 & 36.2 & 49.2 & 17.7 & 35.7 \\
{\color{black!60}Qwen3.5-2B-Instruct} & 59.0 & \hcellc{gaincol}{11}{69.9} & 73.6 & \hcellc{gaincol}{11}{64.4} & \hcellc{gaincol}{11}{37.6} & \hcellc{gaincol}{11}{41.1} & \hcellc{gaincol}{11}{39.5} & \hcellc{gaincol}{11}{50.4} & \hcellc{gaincol}{11}{23.2} & \hcellc{gaincol}{11}{38.3} \\
Base $+$ SFT & \hcellc{gaincol}{17}{61.7} & \hcellc{gaincol}{23}{71.0} & \hcellc{gaincol}{23}{79.9} & \hcellc{gaincol}{23}{74.0} & \hcellc{gaincol}{23}{47.6} & \hcellc{gaincol}{23}{57.0} & \hcellc{gaincol}{23}{48.5} & \hcellc{gaincol}{23}{56.4} & \hcellc{gaincol}{23}{23.5} & \hcellc{gaincol}{23}{46.6} \\
Base $+$ SFT $+$ \predarm{} & \hcellc{gaincol}{34}{65.0\gup{3.3}} & \hcellc{gaincol}{34}{72.4\gup{1.4}} & \hcellc{gaincol}{34}{82.5\gup{2.6}} & \hcellc{gaincol}{34}{76.6\gup{2.6}} & \hcellc{gaincol}{34}{52.5\gup{4.9}} & \hcellc{gaincol}{34}{62.2\gup{5.2}} & \hcellc{gaincol}{34}{50.4\gup{1.9}} & \hcellc{gaincol}{34}{59.3\gup{2.9}} & \hcellc{gaincol}{34}{25.7\gup{2.2}} & \hcellc{gaincol}{34}{50.0\gup{3.4}} \\
\midrule
\rowcolor{black!7}\multicolumn{11}{l}{\textbf{Qwen3.5-4B}}\\
{\color{black!60}Qwen3.5-4B-Base} & 66.3 & 73.4 & 78.5 & 66.7 & 39.9 & 47.5 & 39.3 & 51.2 & 18.3 & 39.3 \\
{\color{black!60}Qwen3.5-4B-Instruct} & \hcellc{plumcol}{11}{67.0} & \hcellc{plumcol}{11}{75.2} & \hcellc{plumcol}{11}{80.1} & \hcellc{plumcol}{11}{68.6} & \hcellc{plumcol}{11}{42.0} & \hcellc{plumcol}{17}{49.8} & \hcellc{plumcol}{23}{48.8} & \hcellc{plumcol}{34}{64.5} & \hcellc{plumcol}{34}{26.7} & \hcellc{plumcol}{34}{46.4} \\
Base $+$ SFT & \hcellc{plumcol}{23}{67.9} & \hcellc{plumcol}{23}{75.8} & \hcellc{plumcol}{23}{83.2} & \hcellc{plumcol}{23}{72.1} & \hcellc{plumcol}{23}{42.2} & \hcellc{plumcol}{17}{49.8} & \hcellc{plumcol}{11}{39.7} & \hcellc{plumcol}{11}{52.3} & \hcellc{plumcol}{11}{20.6} & \hcellc{plumcol}{11}{40.9} \\
Base $+$ SFT $+$ \predarm{} & \hcellc{plumcol}{34}{70.4\gup{2.5}} & \hcellc{plumcol}{34}{77.3\gup{1.5}} & \hcellc{plumcol}{34}{83.7\gup{0.5}} & \hcellc{plumcol}{34}{74.3\gup{2.2}} & \hcellc{plumcol}{34}{44.3\gup{2.1}} & \hcellc{plumcol}{34}{50.3\gup{0.5}} & \hcellc{plumcol}{34}{49.0\gup{9.3}} & \hcellc{plumcol}{23}{59.0\gup{6.7}} & \hcellc{plumcol}{23}{26.1\gup{5.5}} & \hcellc{plumcol}{23}{45.7\gup{4.8}} \\
 
\bottomrule
\end{tabular}}
\end{table}

\begin{figure}[t]
\centering
\includegraphics{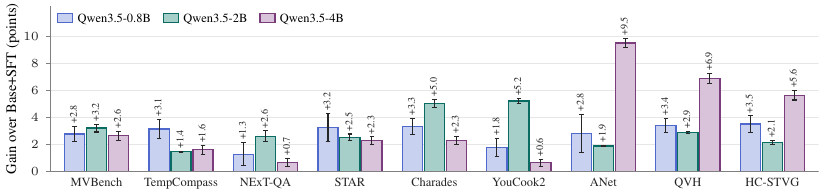}
\caption{\textbf{Gain of Base+SFT+\predarm{} over Base+SFT} on each benchmark (points), averaged over three training runs with different seeds; error bars: 95\% confidence intervals, none of which includes zero (Appendix~\ref{app:seeds}). Table~\ref{tab:main} reports the first run.}
\label{fig:gain}
\end{figure}

\begin{table}[t]
\centering
\small
\caption{\textbf{Comparison with published video LLMs} (\%). Published results from the respective papers \citep{groundedvideollm2024,sevila2023,magevl2026,crpo2026,videochat3_2026,aotd2024,videor1_2025,pointthinker2026,videop2r2025,appo2026,timelens2025,oryx2025}. \textsuperscript{\dag}: TimeLens split. Best in \textbf{bold}, second \underline{underlined}; ``--'': not reported; more in Appendix~\ref{app:external}.}
\label{tab:compare}
\scriptsize
\setlength{\tabcolsep}{5.2pt}
\begin{tabular}{llcccc|ccc}
\toprule
& & \multicolumn{4}{c|}{Video understanding} & \multicolumn{3}{c}{Temporal grounding (mIoU)} \\
\cmidrule(lr){3-6}\cmidrule(lr){7-9}
Method & Size & MVBench & TempC. & NExT-QA & STAR & Charades\textsuperscript{\dag} & ANet\textsuperscript{\dag} & QVH\textsuperscript{\dag} \\
\midrule
Grounded-VideoLLM & 3.8B & 60.0 & \textcolor{black!40}{--} & \textcolor{black!40}{--} & \textcolor{black!40}{--} & 30.0 & 30.0 & 33.4 \\
SeViLA & 4B & \textcolor{black!40}{--} & \textcolor{black!40}{--} & 73.8 & 64.9 & \textcolor{black!40}{--} & \textcolor{black!40}{--} & \textcolor{black!40}{--} \\
Mage-VL & 4B & 65.1 & 62.3 & \underline{83.1} & \textcolor{black!40}{--} & \textcolor{black!40}{--} & \textcolor{black!40}{--} & \textcolor{black!40}{--} \\
CRPO & 4B & 68.6 & 74.2 & \textcolor{black!40}{--} & \textcolor{black!40}{--} & \textcolor{black!40}{--} & \textcolor{black!40}{--} & \textcolor{black!40}{--} \\
VideoChat3 & 4B & \textcolor{black!40}{--} & \underline{75.6} & \textcolor{black!40}{--} & \textcolor{black!40}{--} & \textcolor{black!40}{--} & \textcolor{black!40}{--} & \textcolor{black!40}{--} \\
AoTD & 7B & 55.6 & \textcolor{black!40}{--} & 77.6 & \underline{74.3} & \textcolor{black!40}{--} & \textcolor{black!40}{--} & \textcolor{black!40}{--} \\
Video-R1 & 7B & 63.9 & 73.2 & 76.5 & \textcolor{black!40}{--} & \textcolor{black!40}{--} & \textcolor{black!40}{--} & \textcolor{black!40}{--} \\
PointThinker & 7B & 65.8 & 74.6 & \textcolor{black!40}{--} & \textcolor{black!40}{--} & \textcolor{black!40}{--} & \textcolor{black!40}{--} & \textcolor{black!40}{--} \\
VideoP2R & 7B & 68.1 & 74.5 & \textcolor{black!40}{--} & \textcolor{black!40}{--} & \textcolor{black!40}{--} & \textcolor{black!40}{--} & \textcolor{black!40}{--} \\
APPO & 7B & 64.6 & \textcolor{black!40}{--} & 79.2 & \textcolor{black!40}{--} & \textcolor{black!40}{--} & \textcolor{black!40}{--} & \textcolor{black!40}{--} \\
TimeLens & 7B & \textcolor{black!40}{--} & \textcolor{black!40}{--} & \textcolor{black!40}{--} & \textcolor{black!40}{--} & \underline{48.8} & 46.2 & 56.0 \\
Oryx-1.5 & 32B & \underline{70.1} & \textcolor{black!40}{--} & \textcolor{black!40}{--} & \textcolor{black!40}{--} & \textcolor{black!40}{--} & \textcolor{black!40}{--} & \textcolor{black!40}{--} \\
\midrule
\rowcolor{gaincol!10}Ours (Qwen3.5-2B) & 2B & 65.0 & 72.4 & 82.5 & \textbf{76.6} & \textbf{52.5} & \textbf{50.4} & \textbf{59.3} \\
\rowcolor{plumcol!10}Ours (Qwen3.5-4B) & 4B & \textbf{70.4} & \textbf{77.3} & \textbf{83.7} & \underline{74.3} & 44.3 & \underline{49.0} & \underline{59.0} \\
 
\bottomrule
\end{tabular}
\end{table}

\paragraph{Learning to predict missing visual representations improves video understanding.} The matched results in Table~\ref{tab:main} and Figure~\ref{fig:gain} (radar view in Appendix~\ref{app:grounding}) show that, once the visual latent prediction loss is added to the standard text generation objective, Base+SFT+\predarm{} improves the corresponding standard SFT baseline on multiple downstream tasks at all three Qwen3.5 scales, 0.8B, 2B and 4B, with gains in both video question answering and temporal grounding. The benefit therefore reproduces across model capacities and is not confined to a particular scale.

\paragraph{The comparison is paired within each scale.} All three scales use one data configuration, the same evaluation checkpoint at step 9000 and one evaluation protocol, with no setting tuned for a particular scale, so we measure the contribution of visual prediction mainly through the paired comparison between Base+SFT+\predarm{} and Base+SFT at the same scale. Because all scales share one learning rate and data budget, the 4B model moves least from its base during SFT; its mean grounding mIoU rises by only 1.6 points over the released Base, against 10.9 at 2B and 14.7 at 0.8B, and stays below the released Instruct model. Even so, the prediction objective still improves the corresponding SFT baseline across the 4B benchmarks. Over three runs with different seeds, the nine-benchmark mean gain is 2.8, 3.0 and 3.6 points at 0.8B, 2B and 4B, with 95\% confidence intervals excluding zero on every benchmark (Figure~\ref{fig:gain}).

\paragraph{Comparison with published video LLMs.} Beyond the gains over Base+SFT, our models are competitive with or better than published video LLMs that rely on specialised designs, reinforcement-learning post-training or larger backbones (Table~\ref{tab:compare}). Our 2B model, for example, exceeds the publicly reported results of TimeLens-7B on all three TimeLens benchmarks. These absolute comparisons reflect the backbone and the training data as well as the objective, as our mixture includes the training splits of NExT-QA, STAR, Charades-STA and YouCook2 (Appendix~\ref{app:data}); the contribution of visual prediction is measured by the paired comparison with Base+SFT.

\paragraph{Prediction is a complementary learning signal.} These results show that a prediction task targeting missing visual content can serve as an effective learning signal that complements text generation. With the same backbone and the same language-supervision data, requiring the model to also predict visual representations further improves its ability to answer video questions and to localise the relevant segments. Although the objective is used only during training, its benefit appears in the understanding tasks the model already performs; training needs no additional data, and inference needs no extra module or prediction step.

\subsection{RQ2: Where does the gain come from?}
\label{sec:why}\label{sec:rq2}

To find where the gain of RQ1 comes from, we compare Base+SFT and Base+SFT+\predarm{} with seven further 0.8B models trained under the same protocol (Table~\ref{tab:targets}). Two of them rule out simple explanations: a baseline with as many text passes as our arm averages 57.6 against 58.0 for Base+SFT, so the extra text does not weaken the baseline, and a target taken from another video lowers the average to 56.8, so a second loss by itself does not help.

\begin{figure}[t]
\centering
\vspace{4pt}
\includegraphics{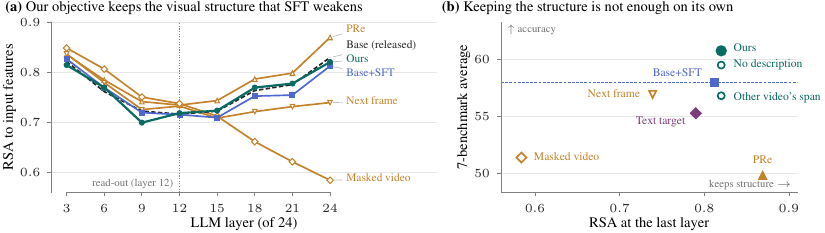}
\vspace{-9pt}
\caption{\textbf{What the objective changes inside the LLM} (Qwen3.5-0.8B; 300 Charades-STA test clips). (a) RSA of the visual tokens with the visual input, by layer. (b) Seven-benchmark average against last-layer RSA for the models of Table~\ref{tab:targets}.}
\label{fig:mech}
\end{figure}

\begin{table}[t]
\centering
\small
\caption{\textbf{Where the gain comes from} (\%). All models are trained as in Table~\ref{tab:main}. RSA and Align: visual structure and alignment of a description with its moment at the last layer, the latter $\times100$ (Appendix~\ref{app:analyses}). \textsuperscript{\ddag}: Base+SFT with as many language-modelling passes as Base+SFT+\predarm{}. Subscripts: difference to Base+SFT at the same scale; Avg: seven-benchmark mean.}
\label{tab:targets}
\setlength{\tabcolsep}{3.3pt}
\renewcommand{\arraystretch}{1.08}
{\color{black}\resizebox{\linewidth}{!}{%
\begin{tabular}{lcc|cccc|cccc}
\toprule
Target of the auxiliary objective (Qwen3.5-0.8B) & RSA & Align & MVBench & TempC. & NExT-QA & STAR & Charades\textsuperscript{\dag} & ANet\textsuperscript{\dag} & QVH\textsuperscript{\dag} & Avg \\
\midrule
\rowcolor{black!7}\multicolumn{11}{l}{\textbf{No auxiliary target}}\\
{\color{black!60}Base+SFT, as in Table~\ref{tab:main}} & 0.812 & 3.38 & \hcellc{indigocol}{26}{56.9} & \hcellc{indigocol}{17}{61.9} & \hcellc{indigocol}{29}{76.9} & \hcellc{indigocol}{26}{69.0} & \hcellc{indigocol}{17}{45.1} & \hcellc{indigocol}{19}{41.6} & \hcellc{indigocol}{17}{54.4} & \hcellc{indigocol}{26}{58.0} \\
{\color{black!60}Base+SFT, text passes matched to ours\textsuperscript{\ddag}} & -- & -- & \hcellc{indigocol}{17}{55.7\gdn{1.2}} & \hcellc{indigocol}{21}{62.0\gup{0.1}} & \hcellc{indigocol}{24}{75.8\gdn{1.1}} & \hcellc{indigocol}{21}{68.9\gdn{0.1}} & \hcellc{indigocol}{21}{45.5\gup{0.4}} & \hcellc{indigocol}{15}{40.6\gdn{1.0}} & \hcellc{indigocol}{21}{55.0\gup{0.6}} & \hcellc{indigocol}{21}{57.6\gdn{0.4}} \\
{\color{black!60}Base+SFT at 2B, as in Table~\ref{tab:main}} & -- & -- & 61.7 & 71.0 & 79.9 & 74.0 & 47.6 & 48.5 & 56.4 & 62.7 \\
{\color{black!60}Base+SFT at 2B, text passes matched to ours\textsuperscript{\ddag}} & -- & -- & 60.7\gdn{1.0} & 70.8\gdn{0.2} & 78.6\gdn{1.3} & 73.7\gdn{0.3} & 47.5\gdn{0.1} & 48.8\gup{0.3} & 56.2\gdn{0.2} & 62.3\gdn{0.4} \\
\midrule
\rowcolor{black!7}\multicolumn{11}{l}{\textbf{Published targets on the visible video}}\\
PRe: input feature of each token & 0.869 & 1.88 & 51.2\gdn{5.7} & \hcellc{indigocol}{4}{59.8\gdn{2.1}} & 61.7\gdn{15.2} & 52.1\gdn{16.9} & \hcellc{indigocol}{4}{40.9\gdn{4.2}} & 36.3\gdn{5.3} & 46.5\gdn{7.9} & 49.8\gdn{8.2} \\
Cambrian-S: the next frame & 0.739 & 0.20 & \hcellc{indigocol}{13}{54.1\gdn{2.8}} & \hcellc{indigocol}{26}{62.1\gup{0.2}} & \hcellc{indigocol}{19}{74.3\gdn{2.6}} & \hcellc{indigocol}{8}{66.0\gdn{3.0}} & \hcellc{indigocol}{13}{44.7\gdn{0.4}} & \hcellc{indigocol}{29}{42.1\gup{0.5}} & \hcellc{indigocol}{26}{55.1\gup{0.7}} & \hcellc{indigocol}{17}{56.9\gdn{1.1}} \\
ST-LLM: own outputs, masked input & 0.584 & 0.21 & \hcellc{indigocol}{4}{52.4\gdn{4.5}} & \hcellc{indigocol}{13}{60.4\gdn{1.5}} & \hcellc{indigocol}{5}{62.9\gdn{14.0}} & \hcellc{indigocol}{4}{52.9\gdn{16.1}} & 40.8\gdn{4.3} & \hcellc{indigocol}{5}{38.5\gdn{3.1}} & \hcellc{indigocol}{4}{51.6\gdn{2.8}} & \hcellc{indigocol}{4}{51.3\gdn{6.7}} \\
\midrule
\rowcolor{black!7}\multicolumn{11}{l}{\textbf{Targets on the removed span}}\\
Span of another video & 0.820 & 2.94 & \hcellc{indigocol}{21}{55.9\gdn{1.0}} & \hcellc{indigocol}{8}{60.1\gdn{1.8}} & \hcellc{indigocol}{10}{72.9\gdn{4.0}} & \hcellc{indigocol}{17}{68.1\gdn{0.9}} & \hcellc{indigocol}{26}{45.8\gup{0.7}} & \hcellc{indigocol}{24}{41.7\gup{0.1}} & \hcellc{indigocol}{13}{53.1\gdn{1.3}} & \hcellc{indigocol}{13}{56.8\gdn{1.2}} \\
Description of the span, as text & 0.790 & 2.37 & \hcellc{indigocol}{8}{52.8\gdn{4.1}} & 57.3\gdn{4.6} & \hcellc{indigocol}{15}{73.3\gdn{3.6}} & \hcellc{indigocol}{13}{67.2\gdn{1.8}} & \hcellc{indigocol}{8}{42.7\gdn{2.4}} & \hcellc{indigocol}{10}{40.5\gdn{1.1}} & \hcellc{indigocol}{8}{53.0\gdn{1.4}} & \hcellc{indigocol}{8}{55.3\gdn{2.7}} \\
The span, without description & 0.820 & 3.07 & \hcellc{indigocol}{30}{58.3\gup{1.4}} & \hcellc{indigocol}{34}{65.3\gup{3.4}} & \hcellc{indigocol}{29}{76.9\gzero} & \hcellc{indigocol}{30}{70.1\gup{1.1}} & \hcellc{indigocol}{30}{47.9\gup{2.8}} & \hcellc{indigocol}{29}{42.1\gup{0.5}} & \hcellc{indigocol}{30}{55.9\gup{1.5}} & \hcellc{indigocol}{30}{59.5\gup{1.5}} \\
The span, with description (ours) & 0.820 & 3.87 & \hcellc{indigocol}{34}{59.6\gup{2.7}} & \hcellc{indigocol}{30}{65.2\gup{3.3}} & \hcellc{indigocol}{34}{78.1\gup{1.2}} & \hcellc{indigocol}{34}{72.0\gup{3.0}} & \hcellc{indigocol}{34}{48.2\gup{3.1}} & \hcellc{indigocol}{34}{44.7\gup{3.1}} & \hcellc{indigocol}{34}{57.5\gup{3.1}} & \hcellc{indigocol}{34}{60.8\gup{2.8}} \\
 
\bottomrule
\end{tabular}}}
\end{table}

Answering a question about a video requires the upper layers of the LLM, where the answer is formed, to retain what the video shows and to align the input language with the moments it refers to. We measure both on 300 Charades-STA test clips (Appendix~\ref{app:analyses}): representational similarity analysis~\citep[RSA;][]{kriegeskorte2008rsa} gives how much of the video's visual structure the hidden states retain, and the alignment of a description is its similarity to its moment minus its similarity to other moments of the same length. Language-only fine-tuning weakens the visual structure in the upper half of the LLM (Figure~\ref{fig:mech}a), to an RSA of 0.812 at the last layer against 0.829 for the released Base, because its loss reaches the visual tokens only through the words of the answer, as also reported for image MLLMs~\citep{pre2026}. With visual prediction the last layer stays at 0.820, and a description is more closely aligned with its moment, 3.87 against 3.38, and attends to it more, 1.59 against 1.54 times its share (Table~\ref{tab:lift}).

Figure~\ref{fig:mech}b plots each model's seven-benchmark average against its last-layer RSA, and Table~\ref{tab:targets} lists its alignment. The three published objectives put their loss directly on the visual tokens: PRe ties each token to its own input feature, which keeps the most structure but weakens the alignment, and has the lowest accuracy; next-frame prediction and masked video modelling, applied at the last layer, weaken both. Predicting the description as text supervises the removed span only through words and weakens both too. All of these fall below Base+SFT. Our objective puts no loss on the visual tokens; its prediction is read out at the middle layer from dedicated tokens that must retrieve the visual content of the context, so it keeps both. Keeping both is not sufficient: the span of another video keeps both yet falls below Base+SFT, so the target must also carry the content of the input video, and the gain grows further when the description names the event.

Taken together, these results point to the prediction task itself as the source of the gain: inferring, under the guidance of a description, the visual content of a moment that the model does not see. Solving this task keeps what the video shows in the layers that form the answer, which language-only training weakens, and keeps language aligned with the moments it refers to, which the objectives on the visual tokens weaken. The benchmarks that rely on these properties improve at every scale. STAR questions about what happens next and about the order of events rise by 2.4, 1.1 and 4.8 points and by 2.7, 1.9 and 1.1 points at 0.8B, 2B and 4B (Table~\ref{tab:category}), and TempCompass and all five grounding benchmarks, which require locating the moment a sentence describes, improve at all three scales (Table~\ref{tab:main}).
 
\subsection{RQ3: Where, and how strongly, should the prediction supervise?}
\label{sec:rq3}

\paragraph{The middle of the network is the most effective place to supervise.} We read out the prediction tokens at depth $L/4$, $L/2$, $3L/4$ or at the last layer $L$, apply the same visual latent prediction objective, and keep every other training setting fixed. Every depth improves on Base+SFT, by 1.6 to 2.8 points on average. Among the four positions, $L/2$ gives the stronger results on most downstream tasks and the most balanced overall performance (Table~\ref{tab:depth}), so we adopt it as the default. Although individual tasks peak at an earlier or a later position, the results show that the effect of visual prediction is sensitive to where the supervision is applied, and that this dependence is captured neither by ``deeper is better'' nor by ``shallower is better''.

\begin{table}[t]
\centering
\small
\caption{\textbf{Read-out depth} (Qwen3.5-0.8B). Subscripts: difference to Base+SFT; Avg: seven-benchmark mean.}
\label{tab:depth}
\setlength{\tabcolsep}{4.2pt}
\resizebox{\linewidth}{!}{%
\begin{tabular}{lcccc|cccc}
\toprule
Read-out & MVBench & TempC. & NExT-QA & STAR & Charades\textsuperscript{\dag} & ANet\textsuperscript{\dag} & QVH\textsuperscript{\dag} & Avg \\
\midrule
{\color{black!60}Base $+$ SFT} & 56.9 & 61.9 & 76.9 & 69.0 & 45.1 & 41.6 & 54.4 & 58.0 \\
$1/4$ depth & \hcellc{indigocol}{34}{59.8\gup{2.9}} & \hcellc{indigocol}{26}{64.3\gup{2.4}} & \hcellc{indigocol}{11}{78.1\gup{1.2}} & \hcellc{indigocol}{23}{72.3\gup{3.3}} & \hcellc{indigocol}{8}{46.0\gup{0.9}} & \hcellc{indigocol}{26}{44.5\gup{2.9}} & \hcellc{indigocol}{26}{55.4\gup{1.0}} & \hcellc{indigocol}{26}{60.1\gup{2.1}} \\
$1/2$ depth (ours) & \hcellc{indigocol}{26}{59.6\gup{2.7}} & \hcellc{indigocol}{34}{65.2\gup{3.3}} & \hcellc{indigocol}{11}{78.1\gup{1.2}} & \hcellc{indigocol}{11}{72.0\gup{3.0}} & \hcellc{indigocol}{34}{48.2\gup{3.1}} & \hcellc{indigocol}{34}{44.7\gup{3.1}} & \hcellc{indigocol}{34}{57.5\gup{3.1}} & \hcellc{indigocol}{34}{60.8\gup{2.8}} \\
$3/4$ depth & \hcellc{indigocol}{8}{58.0\gup{1.1}} & \hcellc{indigocol}{8}{63.2\gup{1.3}} & \hcellc{indigocol}{23}{78.3\gup{1.4}} & \hcellc{indigocol}{11}{72.0\gup{3.0}} & \hcellc{indigocol}{17}{47.5\gup{2.4}} & \hcellc{indigocol}{17}{43.5\gup{1.9}} & \hcellc{indigocol}{8}{54.5\gup{0.1}} & \hcellc{indigocol}{8}{59.6\gup{1.6}} \\
Last layer & \hcellc{indigocol}{17}{58.5\gup{1.6}} & \hcellc{indigocol}{17}{63.3\gup{1.4}} & \hcellc{indigocol}{34}{78.4\gup{1.5}} & \hcellc{indigocol}{34}{72.4\gup{3.4}} & \hcellc{indigocol}{26}{47.7\gup{2.6}} & \hcellc{indigocol}{8}{43.3\gup{1.7}} & \hcellc{indigocol}{17}{55.2\gup{0.8}} & \hcellc{indigocol}{17}{59.8\gup{1.8}} \\
 
\bottomrule
\end{tabular}}
\end{table}

\begin{figure}[t]
\centering
\includegraphics{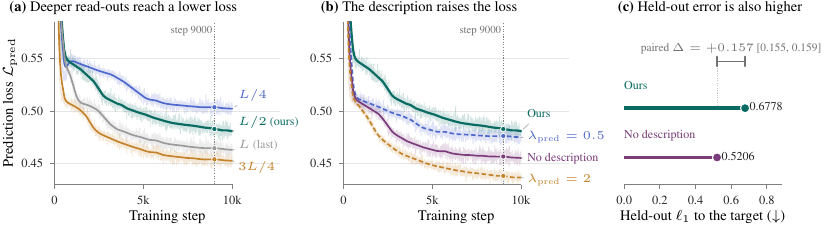}
\caption{\textbf{Prediction loss and prediction error} (Qwen3.5-0.8B). (a, b) Prediction loss over training, raw log (faint) and smoothed; dots mark the evaluated checkpoint. (c) $\ell_1$ on 500 held-out Charades-TimeLens clips, without description; $\Delta$: paired difference with its 95\% CI.}
\label{fig:loss}
\end{figure}

\begin{table}[t]
\centering
\small
\caption{\textbf{Loss weight} (Qwen3.5-0.8B). Notation as in Table~\ref{tab:depth}.}
\label{tab:weight}
\setlength{\tabcolsep}{4.2pt}
\resizebox{\linewidth}{!}{%
\begin{tabular}{lcccc|cccc}
\toprule
Loss weight & MVBench & TempC. & NExT-QA & STAR & Charades\textsuperscript{\dag} & ANet\textsuperscript{\dag} & QVH\textsuperscript{\dag} & Avg \\
\midrule
{\color{black!60}Base $+$ SFT} & 56.9 & 61.9 & 76.9 & 69.0 & 45.1 & 41.6 & \hcellc{indigocol}{23}{54.4} & 58.0 \\
$\lambda_{\mathrm{pred}}=0.5$ & \hcellc{indigocol}{34}{60.0\gup{3.1}} & \hcellc{indigocol}{23}{63.8\gup{1.9}} & \hcellc{indigocol}{34}{78.1\gup{1.2}} & \hcellc{indigocol}{34}{72.0\gup{3.0}} & \hcellc{indigocol}{34}{48.2\gup{3.1}} & \hcellc{indigocol}{23}{44.1\gup{2.5}} & \hcellc{indigocol}{11}{54.3\gdn{0.1}} & \hcellc{indigocol}{23}{60.1\gup{2.1}} \\
$\lambda_{\mathrm{pred}}=1$ (ours) & \hcellc{indigocol}{23}{59.6\gup{2.7}} & \hcellc{indigocol}{34}{65.2\gup{3.3}} & \hcellc{indigocol}{34}{78.1\gup{1.2}} & \hcellc{indigocol}{34}{72.0\gup{3.0}} & \hcellc{indigocol}{34}{48.2\gup{3.1}} & \hcellc{indigocol}{34}{44.7\gup{3.1}} & \hcellc{indigocol}{34}{57.5\gup{3.1}} & \hcellc{indigocol}{34}{60.8\gup{2.8}} \\
$\lambda_{\mathrm{pred}}=2$ & \hcellc{indigocol}{11}{58.3\gup{1.4}} & \hcellc{indigocol}{11}{63.3\gup{1.4}} & \hcellc{indigocol}{17}{77.0\gup{0.1}} & \hcellc{indigocol}{17}{70.9\gup{1.9}} & \hcellc{indigocol}{17}{48.0\gup{2.9}} & \hcellc{indigocol}{11}{42.1\gup{0.5}} & 54.0\gdn{0.4} & \hcellc{indigocol}{11}{59.1\gup{1.1}} \\
 
\bottomrule
\end{tabular}}
\end{table}

\paragraph{A lower prediction loss does not mean a larger gain.} To understand this further, we compare the training dynamics of the prediction objective at different depths. As Figure~\ref{fig:loss}a shows, deeper read-outs reach a lower prediction loss for most of training and enter the low-loss regime earlier. This trend does not carry over to downstream performance; the deeper read-outs attain a lower prediction loss, yet their downstream results do not surpass those at $L/2$. Within the configurations compared, the level of the prediction loss alone is therefore not sufficient to judge the final downstream benefit, and the position at which the prediction supervision is applied matters as well.

This preference for the middle echoes PRe \citep{pre2026}, whose predictive regularisation of intermediate MLLM features works best at the middle layer and can hurt at the last, and related image-MLLM objectives \citep{viral2025,olavlm2024,latentdenoising2026}; we observe it for the latents of a missing video span.

\paragraph{A larger weight does not bring better understanding.} We set the weight $\lambda_{\mathrm{pred}}$ of the visual prediction loss to $0.5$, $1$ and $2$ and keep every other training setting fixed. As Table~\ref{tab:weight} shows, downstream performance differs clearly across the three weights, and increasing $\lambda_{\mathrm{pred}}$ does not bring a consistent improvement. The weight of the prediction loss and the gain in video understanding are thus not in a simple positive relation; among the settings tested, $\lambda_{\mathrm{pred}}=1$ gives the best overall performance and serves as the default. All three weights improve on Base+SFT. A weight that is too large lets the prediction objective compete with the text loss for the shared parameters; $\lambda_{\mathrm{pred}}=2$ is below $\lambda_{\mathrm{pred}}=1$ on all seven benchmarks.

\subsection{RQ4: What does the language in the prediction view contribute?}
\label{sec:rq4}

\begin{table}[t]
\centering
\small
\caption{\textbf{Description in the prediction view} (Qwen3.5-0.8B). Notation as in Table~\ref{tab:depth}.}
\label{tab:desc}
\setlength{\tabcolsep}{4.2pt}
\resizebox{\linewidth}{!}{%
\begin{tabular}{lcccc|cccc}
\toprule
Prediction view & MVBench & TempC. & NExT-QA & STAR & Charades\textsuperscript{\dag} & ANet\textsuperscript{\dag} & QVH\textsuperscript{\dag} & Avg \\
\midrule
{\color{black!60}Base $+$ SFT} & 56.9 & 61.9 & 76.9 & 69.0 & 45.1 & 41.6 & 54.4 & 58.0 \\
Description removed & \hcellc{indigocol}{17}{58.3\gup{1.4}} & \hcellc{indigocol}{34}{65.3\gup{3.4}} & 76.9\gzero & \hcellc{indigocol}{17}{70.1\gup{1.1}} & \hcellc{indigocol}{17}{47.9\gup{2.8}} & \hcellc{indigocol}{17}{42.1\gup{0.5}} & \hcellc{indigocol}{17}{55.9\gup{1.5}} & \hcellc{indigocol}{17}{59.5\gup{1.5}} \\
With description (ours) & \hcellc{indigocol}{34}{59.6\gup{2.7}} & \hcellc{indigocol}{17}{65.2\gup{3.3}} & \hcellc{indigocol}{34}{78.1\gup{1.2}} & \hcellc{indigocol}{34}{72.0\gup{3.0}} & \hcellc{indigocol}{34}{48.2\gup{3.1}} & \hcellc{indigocol}{34}{44.7\gup{3.1}} & \hcellc{indigocol}{34}{57.5\gup{3.1}} & \hcellc{indigocol}{34}{60.8\gup{2.8}} \\
 
\bottomrule
\end{tabular}}
\end{table}

\paragraph{The text condition further strengthens the benefit of visual prediction for video understanding.} We remove the textual description from the prediction branch while keeping the visual context and the original language supervision, with all other training settings unchanged; downstream evaluation still uses the complete video and the original questions. As Table~\ref{tab:desc} shows, the variant without text still outperforms standard SFT overall, and the full model improves further. With the temporal information of the target and the original language supervision retained, visual latent prediction thus provides effective complementary supervision even without the textual description in the prediction branch, and conditioning the prediction on the text increases this benefit further.

\paragraph{The additional gain is not reflected in a lower visual prediction error.} Figure~\ref{fig:loss}b shows that the variant without text reaches a lower prediction loss late in training, yet its downstream performance remains below the full model. We further run a diagnostic on 500 paired test samples from Charades-TimeLens, comparing the two models on identical inputs, the same videos with the same spans removed and no description, against the same teacher representations (Appendix~\ref{app:heldout}). The mean normalised $\ell_1$ prediction error is $0.6778$ for the model with text and $0.5206$ for the model without it (Figure~\ref{fig:loss}c). The training loss, measured in each model's own format (Figure~\ref{fig:loss}b), and the input-matched diagnostic (Figure~\ref{fig:loss}c) agree; among the configurations compared, a lower auxiliary prediction error does not necessarily correspond to better downstream video understanding.

\subsection{RQ5: Does visual latent prediction extend to ordinary video--text data?}
\label{sec:rq5}

\begin{table}[t]
\centering
\small
\caption{\textbf{Data for the prediction stream} (Qwen3.5-0.8B). Notation as in Table~\ref{tab:depth}.}
\label{tab:caption}
\setlength{\tabcolsep}{4.2pt}
\resizebox{\linewidth}{!}{%
\begin{tabular}{lcccc|cccc}
\toprule
Prediction data & MVBench & TempC. & NExT-QA & STAR & Charades\textsuperscript{\dag} & ANet\textsuperscript{\dag} & QVH\textsuperscript{\dag} & Avg \\
\midrule
{\color{black!60}Base $+$ SFT} & 56.9 & 61.9 & 76.9 & 69.0 & 45.1 & 41.6 & 54.4 & 58.0 \\
Captions, random span & \hcellc{indigocol}{34}{59.6\gup{2.7}} & \hcellc{indigocol}{17}{63.9\gup{2.0}} & \hcellc{indigocol}{17}{77.6\gup{0.7}} & \hcellc{indigocol}{17}{71.9\gup{2.9}} & \hcellc{indigocol}{17}{46.9\gup{1.8}} & \hcellc{indigocol}{17}{44.1\gup{2.5}} & \hcellc{indigocol}{17}{56.1\gup{1.7}} & \hcellc{indigocol}{17}{60.0\gup{2.0}} \\
Grounded descriptions (ours) & \hcellc{indigocol}{34}{59.6\gup{2.7}} & \hcellc{indigocol}{34}{65.2\gup{3.3}} & \hcellc{indigocol}{34}{78.1\gup{1.2}} & \hcellc{indigocol}{34}{72.0\gup{3.0}} & \hcellc{indigocol}{34}{48.2\gup{3.1}} & \hcellc{indigocol}{34}{44.7\gup{3.1}} & \hcellc{indigocol}{34}{57.5\gup{3.1}} & \hcellc{indigocol}{34}{60.8\gup{2.8}} \\
 
\bottomrule
\end{tabular}}
\end{table}

\paragraph{Visual latent prediction still improves video understanding on ordinary video--text data.} The default scheme uses temporal grounding data and determines the segment to predict from the annotated start and end times of an event. We further ask whether the objective still brings a downstream benefit when the prediction task no longer relies on manually annotated event intervals. To this end, we replace the training data of the prediction branch with ordinary video--caption pairs and construct the prediction target by random sampling, which tests whether the objective extends to video--text data without event-level temporal annotation.

Specifically, for each video we randomly select a contiguous segment covering 25\% of its duration as the prediction target, and its position may vary within the valid time range of the video, so its start and end need not coincide with the boundaries of any event. The caption of the video serves as a video-level text condition and is not required to be aligned with the randomly selected segment at the event level. All other components follow the default scheme, including the extraction of teacher representations, the visual latent prediction loss and joint training.

As Table~\ref{tab:caption} shows, with the language supervision branch unchanged, building the visual prediction task from video--caption data still yields better video understanding than standard SFT. The prediction branch can therefore construct effective auxiliary prediction tasks from video--caption data without event-level temporal annotation, and its benefit is not confined to the default construction from grounding data. Because this experiment changes both the source of the prediction data and the construction of the target segment, we regard it mainly as a test of how far the data applicability of the objective extends, and not as a separate quantification of what event alignment contributes.
\section{Related Work}
\label{sec:related}

\paragraph{Visual prediction as self-supervision.}
World models learn how an environment evolves and let agents act by imagining future observations \citep{dreamerv3,genie2024,leworldmodel2026}, and large-scale video generative pre-training transfers to robot manipulation \citep{gr1_2024}. For representation learning, masked modelling reconstructs hidden pixels or features \citep{mae2021,maskfeat2021,videomae2022}, and joint-embedding predictive architectures predict hidden content in a learned feature space \citep{assran2023ijepa,bardes2024vjepa,assran2025vjepa2}, with many recent variants \citep{xu2025nepa,salt2026,factorized2026,whyaux2025}. Unified multimodal models go further and combine visual generation with understanding in one network \citep{showo2025,bagel2025,vilau2025}. These works establish prediction as a strong training signal, yet they seldom ask what it contributes to a language model's understanding.

\paragraph{Visual objectives in multimodal LLM training.}
A growing line of work brings visual targets into the training of multimodal LLMs. Image MLLMs reconstruct, distil, align or denoise visual features at the hidden states of the LLM \citep{ross2024,olavlm2024,viral2025,ross3d2025,latentdenoising2026,jarvis2025,pre2026}, other models read predictions out of dedicated tokens \citep{vljepa2025,pearl2026,llmjepa2025}, and video models predict masked frames, future latents or the task outcome itself \citep{violet2021,lavender2022,vindlu2022,umt2023,violetv2_2022,cambrians2025,orca2026,ivt2026,futurel1_2026,vlajepa2026,jepavla2026,mirage2026}. What these objectives do for understanding remains unclear. Reported gains concentrate on image perception, studies of unified models find small or architecture-dependent effects of generation on understanding \citep{ummsynergy2026}, next-frame prediction during video instruction tuning leaves general benchmarks nearly unchanged \citep{cambrians2025}, and auxiliary prediction losses can improve without any downstream benefit \citep{repwithoutreward2026,cosinemisleads2026}. Unlike the next-frame target of Cambrian-S, which the adjacent frame largely reveals, our target is a removed multi-second span that cannot be copied from neighbouring frames. These objectives differ in whether the target is visible in the LLM input, as for ROSS, PRe \citep{ross2024,pre2026} and ST-LLM \citep{stllm2024}, and in what selects it, from every visual token, a random mask or the next time step to, in our case, the description of a removed span (Appendix~\ref{app:positioning}).

To our knowledge, no prior work has examined systematically, with matched data across model scales, whether a visual prediction objective improves video LLMs on general question answering and temporal grounding; meanwhile, captions and temporally grounded sentences enter training only as text to be generated \citep{vtimellm2023,timechat2023,momentor2024,lita2024,vtgllm2024,timemarker2024,chrono2024,trace2024,groundedvideollm2024,etbench2024,videomind2025,timerefine2024}, and whether such supervision helps general understanding is unsettled \citep{timesuite2024,hawkeye2024,taskpref2024}.
\section{Limitations}
\label{sec:discussion}

Our study focuses on how visual prediction benefits understanding; whether stronger understanding in turn improves visual prediction or generation is a natural next question that we leave to future work. Our experiments use the Qwen3.5 family, with the published objectives of Table~\ref{tab:targets} reproduced at 0.8B; extending the study to other model families and scales would further confirm its generality.
\section{Conclusion}
\label{sec:conclusion}
We presented, to our knowledge, the first systematic study of how visual prediction affects understanding in video LLMs. Learning to predict the latent features of a removed, described span improves video understanding and temporal grounding at every scale we study, and the objective extends from temporally grounded data to ordinary video--caption pairs. Our analysis traces the gain to predicting, under the guidance of a description, the visual content of a moment that the model does not see. These results establish visual prediction as complementary supervision for video LLMs.
 
\subsection*{Ethics statement}
This work studies visual prediction as a training objective for video LLMs on established public video benchmarks and does not introduce new human-subject data collection. All training and evaluation data are publicly available datasets, and all model architectures used in this work are open source. The experiments are intended for research and benchmark analysis rather than direct deployment in user-facing systems. Any deployment of video understanding systems should separately evaluate privacy, domain shift, calibration and potential performance disparities across user populations.

\subsection*{Reproducibility statement}
All training and evaluation data used in this work are publicly available datasets. The training objective is specified in Section~\ref{sec:method}, the backbones and arms in Section~\ref{sec:setup}, and the implementation details and data in Appendices~\ref{app:hparams} and~\ref{app:data}; Appendix~\ref{app:noleak} reports the check that no removed content reaches the predictor. We will release the code upon acceptance.

\subsection*{AI use statement}
During preparation, the authors used AI assistants for language polishing, LaTeX formatting, consistency checking and coding assistance. AI tools did not generate experimental results or automatically validate references. All claims, analyses, citations and final decisions were manually verified and approved by the authors, who bear full responsibility for the manuscript.
 
\bibliography{refs}
\bibliographystyle{iclr2027_conference}

\clearpage
\appendix
\raggedbottom
\section{Positioning}
\label{app:positioning}
\begin{table}[H]
\centering
\small
\caption{\textbf{Positioning} of our objective among related objectives.}
\label{tab:positioning}
\resizebox{\linewidth}{!}{%
\begin{tabular}{lccccc}
\toprule
Method & Target space & Read-out & Infer.\ cost & Regime & Target defined by \\
\midrule
I-JEPA / V-JEPA & own encoder (EMA) & patch & --- & pre-train & appearance \\
NEPA & own encoder (co-trained) & patch & --- & pre-train & appearance \\
Orca & frozen ViT & learnable query & 0 & cont.\ pre-train & appearance $+$ event text \\
Ross3D / Latent Denoising & frozen VAE / CLIP & masked position & 0 & SFT & appearance \\
PEARL / LLM-JEPA & own hidden states & \texttt{[PRED]} token & 0 & SFT & trajectory \\
TimeSuite / Tarsier2 & --- (text) & text & 0 & SFT & language $+$ time \\
E.T.~Chat / TimeRefine & frame emb.\ / span & special token & head kept / dropped & SFT & language $+$ time \\
\textbf{Ours} & frozen ViT & \gtok{}, direct & 0 & SFT & \textbf{language $+$ time} \\
\bottomrule
\end{tabular}}
\end{table}

\paragraph{Target and selection.} Table~\ref{tab:axes} compares our objective with four objectives along the two axes of Section~\ref{sec:related}: whether the target is visible in the LLM input, and what selects it. Only the next-frame target of Cambrian-S and ours are absent from the input; ours is the only one selected by language.

\begin{table}[H]
\centering
\small
\caption{\textbf{Target and selection} of the objectives closest to ours. Visible: the target is visible in the LLM input.}
\label{tab:axes}
\footnotesize
\setlength{\tabcolsep}{4pt}
\begin{tabular}{@{}>{\raggedright\arraybackslash}m{3.15cm} >{\raggedright\arraybackslash}m{4.35cm} >{\centering\arraybackslash}m{1.1cm} >{\raggedright\arraybackslash}m{2.3cm} >{\raggedright\arraybackslash}m{1.9cm}@{}}
\toprule
Method & Target & Visible & Selected by & Setting \\
\midrule
ROSS \citep{ross2024} & latents of the input image (denoising) & yes & every visual token & image MLLM \\
PRe \citep{pre2026} & pre-LLM features of the same visual tokens, from a middle layer & yes & every visual token & image MLLM \\
ST-LLM \citep{stllm2024} & the LLM's own outputs at unmasked positions on the full input & yes & random masking & video LLM \\
Cambrian-S \citep{cambrians2025} & encoder feature of the next frame & no & the next time step & video LLM \\
\textbf{Ours} & frozen features of a removed span of several seconds & no & a description of the span & video LLM \\
\bottomrule
\end{tabular}
\end{table}

\section{Full Temporal-Grounding Results}
\label{app:grounding}
\begin{figure}[H]
\centering
\includegraphics{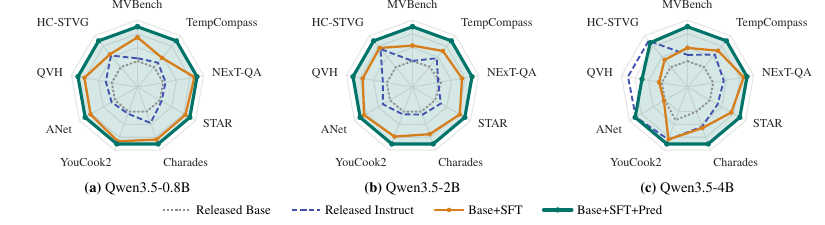}
\caption{\textbf{Table~\ref{tab:main} as radar charts.} Each axis has its own linear scale.}
\label{fig:radar}
\end{figure}

Table~\ref{tab:main} reports mIoU; Table~\ref{tab:recall} gives R@0.5 and R@0.7 for the same rows. Figure~\ref{fig:radar} shows Table~\ref{tab:main} as radar charts.

\begin{table}[H]
\centering\small
\caption{Temporal grounding, R@0.5 / R@0.7 (\%). Notation as in Table~\ref{tab:main}.}
\label{tab:recall}
\resizebox{\linewidth}{!}{%
\begin{tabular}{lcccccccccc}
\toprule
& \multicolumn{2}{c}{Charades\textsuperscript{\dag}} & \multicolumn{2}{c}{YouCook2} & \multicolumn{2}{c}{ANet\textsuperscript{\dag}} & \multicolumn{2}{c}{QVH\textsuperscript{\dag}} & \multicolumn{2}{c}{HC-STVG} \\
\cmidrule(lr){2-3}\cmidrule(lr){4-5}\cmidrule(lr){6-7}\cmidrule(lr){8-9}\cmidrule(lr){10-11}
Model & R@0.5 & R@0.7 & R@0.5 & R@0.7 & R@0.5 & R@0.7 & R@0.5 & R@0.7 & R@0.5 & R@0.7 \\
\midrule
\rowcolor{black!7}\multicolumn{11}{l}{\textbf{Qwen3.5-0.8B}}\\
{\color{black!60}Qwen3.5-0.8B-Base} & 24.1 & 12.0 & 31.0 & \hcellc{indigocol}{11}{16.6} & \hcellc{indigocol}{11}{27.9} & \hcellc{indigocol}{11}{17.8} & 43.0 & \hcellc{indigocol}{11}{31.2} & 16.2 & \hcellc{indigocol}{17}{11.9} \\
{\color{black!60}Qwen3.5-0.8B-Instruct} & \hcellc{indigocol}{11}{28.6} & \hcellc{indigocol}{11}{15.1} & \hcellc{indigocol}{11}{31.5} & 16.3 & 26.7 & 15.2 & \hcellc{indigocol}{11}{43.5} & 28.3 & \hcellc{indigocol}{11}{17.6} & 11.5 \\
Base $+$ SFT & \hcellc{indigocol}{23}{50.9} & \hcellc{indigocol}{23}{25.8} & \hcellc{indigocol}{23}{60.0} & \hcellc{indigocol}{23}{38.3} & \hcellc{indigocol}{23}{44.8} & \hcellc{indigocol}{23}{29.4} & \hcellc{indigocol}{23}{58.3} & \hcellc{indigocol}{23}{43.0} & \hcellc{indigocol}{23}{18.9} & \hcellc{indigocol}{17}{11.9} \\
Base $+$ SFT $+$ \predarm{} & \hcellc{indigocol}{34}{54.6\gup{3.7}} & \hcellc{indigocol}{34}{28.9\gup{3.1}} & \hcellc{indigocol}{34}{62.7\gup{2.7}} & \hcellc{indigocol}{34}{41.3\gup{3.0}} & \hcellc{indigocol}{34}{48.0\gup{3.2}} & \hcellc{indigocol}{34}{32.3\gup{2.9}} & \hcellc{indigocol}{34}{60.4\gup{2.1}} & \hcellc{indigocol}{34}{46.5\gup{3.5}} & \hcellc{indigocol}{34}{23.3\gup{4.4}} & \hcellc{indigocol}{34}{16.5\gup{4.6}} \\
\midrule
\rowcolor{black!7}\multicolumn{11}{l}{\textbf{Qwen3.5-2B}}\\
{\color{black!60}Qwen3.5-2B-Base} & \hcellc{gaincol}{11}{36.7} & \hcellc{gaincol}{11}{19.9} & 43.2 & \hcellc{gaincol}{11}{26.1} & 38.9 & \hcellc{gaincol}{11}{26.1} & \hcellc{gaincol}{11}{52.9} & \hcellc{gaincol}{11}{40.0} & 15.0 & 9.5 \\
{\color{black!60}Qwen3.5-2B-Instruct} & 32.2 & 17.8 & \hcellc{gaincol}{11}{44.7} & 25.8 & \hcellc{gaincol}{11}{39.3} & 24.4 & 51.2 & 38.2 & \hcellc{gaincol}{11}{17.6} & \hcellc{gaincol}{11}{10.2} \\
Base $+$ SFT & \hcellc{gaincol}{23}{52.2} & \hcellc{gaincol}{23}{28.2} & \hcellc{gaincol}{23}{65.2} & \hcellc{gaincol}{23}{43.4} & \hcellc{gaincol}{23}{52.8} & \hcellc{gaincol}{23}{35.0} & \hcellc{gaincol}{23}{59.1} & \hcellc{gaincol}{23}{45.3} & \hcellc{gaincol}{23}{18.2} & \hcellc{gaincol}{23}{11.0} \\
Base $+$ SFT $+$ \predarm{} & \hcellc{gaincol}{34}{60.1\gup{7.9}} & \hcellc{gaincol}{34}{31.6\gup{3.4}} & \hcellc{gaincol}{34}{71.6\gup{6.4}} & \hcellc{gaincol}{34}{50.2\gup{6.8}} & \hcellc{gaincol}{34}{55.4\gup{2.6}} & \hcellc{gaincol}{34}{37.8\gup{2.8}} & \hcellc{gaincol}{34}{62.5\gup{3.4}} & \hcellc{gaincol}{34}{47.2\gup{1.9}} & \hcellc{gaincol}{34}{22.6\gup{4.4}} & \hcellc{gaincol}{34}{15.0\gup{4.0}} \\
\midrule
\rowcolor{black!7}\multicolumn{11}{l}{\textbf{Qwen3.5-4B}}\\
{\color{black!60}Qwen3.5-4B-Base} & 38.1 & \hcellc{plumcol}{11}{20.7} & 53.0 & \hcellc{plumcol}{11}{35.1} & \hcellc{plumcol}{11}{43.1} & \hcellc{plumcol}{23}{36.2} & \hcellc{plumcol}{11}{54.9} & \hcellc{plumcol}{11}{43.8} & 15.5 & 10.9 \\
{\color{black!60}Qwen3.5-4B-Instruct} & \hcellc{plumcol}{11}{38.4} & 19.1 & \hcellc{plumcol}{11}{55.3} & 33.2 & \hcellc{plumcol}{23}{50.0} & \hcellc{plumcol}{11}{35.4} & \hcellc{plumcol}{34}{68.3} & \hcellc{plumcol}{34}{55.5} & \hcellc{plumcol}{23}{22.3} & \hcellc{plumcol}{23}{13.7} \\
Base $+$ SFT & \hcellc{plumcol}{23}{41.7} & \hcellc{plumcol}{23}{22.4} & \hcellc{plumcol}{23}{56.3} & \hcellc{plumcol}{34}{37.9} & 42.0 & 29.5 & 54.8 & 43.5 & \hcellc{plumcol}{11}{17.3} & \hcellc{plumcol}{11}{12.2} \\
Base $+$ SFT $+$ \predarm{} & \hcellc{plumcol}{34}{45.6\gup{3.9}} & \hcellc{plumcol}{34}{25.5\gup{3.1}} & \hcellc{plumcol}{34}{56.4\gup{0.1}} & \hcellc{plumcol}{23}{37.6\gdn{0.3}} & \hcellc{plumcol}{34}{53.6\gup{11.6}} & \hcellc{plumcol}{34}{37.4\gup{7.9}} & \hcellc{plumcol}{23}{61.2\gup{6.4}} & \hcellc{plumcol}{23}{49.2\gup{5.7}} & \hcellc{plumcol}{34}{22.8\gup{5.5}} & \hcellc{plumcol}{34}{16.1\gup{3.9}} \\
 
\bottomrule
\end{tabular}}
\end{table}

\section{Comparison with Public Models}
\label{app:external}
Table~\ref{tab:external} extends the comparison of Table~\ref{tab:compare} on TempCompass, multiple-choice split, to a wider set of published open video LLMs grouped by size. Published scores are copied from the cited tables and keep their own settings. Much of our absolute level comes from the backbone: the released Qwen3.5-4B-Instruct already scores 75.2, and the objective adds 3.3, 1.4 and 1.5 points over Base+SFT at the three scales.

\begin{table}[H]
\centering
\small
\caption{\textbf{TempCompass, multiple-choice split} (\%). Published scores from VideoChat3\textsuperscript{a} \citep{videochat3_2026}, LLaVA-OneVision-2\textsuperscript{b} \citep{llavaov2_2026} and PerceptionLM\textsuperscript{c} \citep{plm2025}.}
\label{tab:external}
\begin{minipage}[t]{0.49\linewidth}\centering
\begin{tabular}[t]{lc}
\toprule
Model & TempC. \\
\midrule
\rowcolor{black!6}\multicolumn{2}{l}{\emph{Up to 3B}}\\
InternVL2.5-1B & 56.4\textsuperscript{c} \\
Qwen2-VL-2B & 62.3\textsuperscript{c} \\
Qwen2.5-VL-3B & 63.0\textsuperscript{c} \\
PLM-1B & 64.6\textsuperscript{c} \\
PLM-3B & 69.3\textsuperscript{c} \\
\cmidrule(lr){1-2}
Qwen3.5-0.8B-Instruct & 61.0 \\
\quad Base $+$ SFT & 61.9 \\
\rowcolor{indigocol!8}\quad Base $+$ SFT $+$ \predarm{} & 65.2 \\
\cmidrule(lr){1-2}
Qwen3.5-2B-Instruct & 69.9 \\
\quad Base $+$ SFT & 71.0 \\
\rowcolor{indigocol!8}\quad Base $+$ SFT $+$ \predarm{} & 72.4 \\
\midrule
\rowcolor{black!6}\multicolumn{2}{l}{\emph{About 4B}}\\
InternVL2.5-4B & 65.2\textsuperscript{c} \\
InternVL3.5-4B & 68.8\textsuperscript{a} \\
Qwen3-VL-4B & 70.8\textsuperscript{a} \\
Molmo2-4B & 72.8\textsuperscript{a} \\
VideoChat3-4B & 75.6\textsuperscript{a} \\
\cmidrule(lr){1-2}
Qwen3.5-4B-Instruct & 75.2 \\
\quad Base $+$ SFT & 75.8 \\
\rowcolor{indigocol!8}\quad Base $+$ SFT $+$ \predarm{} & 77.3 \\
 
\bottomrule
\end{tabular}
\end{minipage}\hfill
\begin{minipage}[t]{0.40\linewidth}\centering
\begin{tabular}[t]{lc}
\toprule
Model & TempC. \\
\midrule
\rowcolor{black!6}\multicolumn{2}{l}{\emph{7B--8B}}\\
LLaVA-OV-1.5-8B & 57.5\textsuperscript{b} \\
Video-XL2-8B & 58.5\textsuperscript{a} \\
LLaVA-Video-7B & 66.6\textsuperscript{a} \\
VideoLLaMA3-7B & 68.1\textsuperscript{a} \\
VideoChat-Flash-7B & 69.4\textsuperscript{a} \\
InternVideo2.5-8B & 70.1\textsuperscript{a} \\
InternVL3.5-8B & 70.4\textsuperscript{b} \\
MiniCPM-V-4.5-8B & 72.7\textsuperscript{a} \\
PLM-8B & 72.7\textsuperscript{a} \\
Qwen3-VL-8B & 74.3\textsuperscript{b} \\
Eagle2.5-8B & 74.4\textsuperscript{a} \\
LLaVA-OV-2-8B & 74.5\textsuperscript{b} \\
Keye-VL-1.5-8B & 75.5\textsuperscript{b} \\
 
\bottomrule
\end{tabular}
\end{minipage}
\end{table}

\section{Compute Matching}
\label{app:cost}
Compute is matched between the two arms (Section~\ref{sec:setup}), and the baseline already sees more text-supervised passes (Table~\ref{tab:hparams}). Between its 4k- and 6k-step checkpoints, Base+SFT at 4B changes no benchmark by more than $0.4$ points; additional language supervision does not close the gap, whereas the prediction objective does. At inference the prediction stream does not exist, and the deployed model has the architecture, parameter count and latency of its SFT counterpart.

\section{No-leakage Assertion}
\label{app:noleak}
Section~\ref{sec:lgrd} claims that no information passes between the removed span and the rest of the input. The claim rests on two structural facts: the vision encoder computes attention within a temporal group, so a group's features depend on its own pixels only; and the removed groups are not in the sequence at all. The second holds by construction; we verify the first with an executable check rather than by reading the source. On tiny randomly initialised vision towers of each encoder family, with the released patch, temporal-patch and merge settings, we encode eight groups and treat the fourth as removed. We then (i) replace the pixels of the removed group with noise and measure the change of the merged features of the retained groups, and (ii) replace the pixels of every retained group and measure the change of the removed group's features, which form the target. Both must be exactly zero: (i) shows that the retained input carries no removed pixels, and (ii) that the target carries no retained ones. The perturbed side must change, otherwise the perturbation never reached the encoder and the test is vacuous.

\begin{table}[H]
\centering\small
\caption{Encoder locality: maximum absolute change of the merged features under the two perturbations.}
\label{tab:noleak}
\begin{tabular}{lcccc}
\toprule
& \multicolumn{2}{c}{(i) removed group perturbed} & \multicolumn{2}{c}{(ii) retained groups perturbed} \\
\cmidrule(lr){2-3}\cmidrule(lr){4-5}
Family & retained & removed & removed (target) & retained \\
\midrule
Qwen3-VL & 0.000 & 0.110 & 0.000 & 0.120 \\
Qwen2.5-VL & 0.000 & 0.137 & 0.000 & 0.129 \\
Qwen3.5 & 0.000 & 0.113 & 0.000 & 0.119 \\
\bottomrule
\end{tabular}
\end{table}

\section{Held-out Prediction Error}
\label{app:heldout}
Figure~\ref{fig:loss}c compares the model trained with the description and the model trained without it on 500 clips with an annotated span from the Charades-TimeLens test split, both at step 9000. Both models receive identical inputs, the same video with the same span removed and no description, and are compared with the same frozen targets of that span. We withhold the description so that the comparison is on identical inputs and the error reflects only what each model has learned to infer from visual context; providing it to one model alone would confound the comparison with the extra input. The comparison in each model's own training format is given by the training curves in Figure~\ref{fig:loss}b, where the model trained with descriptions also attains the higher prediction loss late in training. The error is the normalised $\ell_1$ of Equation~\plaineqref{eq:lgrd}, averaged over the tokens of the span and then over clips, and the figure reports the paired difference between the two models with its 95\% confidence interval.

\section{Implementation Details}
\label{app:hparams}
Table~\ref{tab:hparams} lists every setting of the runs in Table~\ref{tab:main}; all arms at a given scale share them, except that Base+SFT has no prediction stream. The prediction token \gtok{} is a single row added to the embedding matrix, initialised at random like the vocabulary embeddings, and one copy is appended per missing visual token, at the spatio-temporal position of that token. Its hidden states at half the depth of the LM are compared to the target without any projection, because the merged visual features already live in the LM embedding space and the $M$ read-outs match the $M$ target tokens one to one.

\begin{table}[tbp]
\centering\small
\caption{\textbf{Training settings of the two arms.} Both arms use the same steps, batch size and number of forward passes at every scale.}
\label{tab:hparams}
\setlength{\tabcolsep}{4pt}
\begin{tabular}{@{}p{0.2\linewidth}p{0.34\linewidth}p{0.38\linewidth}@{}}
\toprule
Setting & Base+SFT & Base+SFT+\predarm{} \\
\midrule
Backbones & \multicolumn{2}{l}{Qwen3.5-0.8B, 2B, 4B (Base checkpoints)} \\
Trainable & LLM; vision encoder and merger frozen & LLM and the prediction-token embedding; vision encoder and merger frozen \\
Video input & \multicolumn{2}{l}{2\,fps, one group per second, at most 128 frames} \\
Learning rate & \multicolumn{2}{l}{$2\times10^{-6}$} \\
Data pool & \multicolumn{2}{p{0.72\linewidth}}{572K language-modelling samples (including the grounding descriptions as text); 196K prediction samples} \\
\midrule
Evaluated step & 9000 & 9000 \\
Global batch & 128 & 128 \\
Batch composition & 128 language-modelling & 96 language-modelling $+$ 32 prediction ($3{:}1$) \\
Language-modelling passes & $\approx$1.15M ($\approx$2.0 epochs) & $\approx$864K ($\approx$1.5 epochs) \\
Prediction passes & 0 & $\approx$288K ($\approx$1.5 epochs) \\
Total forward passes & $\approx$1.15M & $\approx$1.15M \\
\midrule
Loss & $\mathcal{L}_{\mathrm{CE}}$ & $\mathcal{L}_{\mathrm{CE}}+\lambda_{\mathrm{pred}}\mathcal{L}_{\mathrm{pred}}$, $\lambda_{\mathrm{pred}}=1$ \\
Prediction target & -- & merged tokens of the removed span from the frozen encoder and merger, detached \\
Read-out & -- & $M$ prediction tokens, one per missing visual token, at half depth, no projection head \\
Prediction loss & -- & $\ell_1$ between layer-normalised predictions and targets, averaged over tokens and dimensions \\
\bottomrule
\end{tabular}
\end{table}

\section{Data}
\label{app:data}
The training mixture combines question--answer data from LLaVA-Video-178K \citep{llavavideo2024}, YouCook2 \citep{youcook2_2018}, NExT-QA \citep{nextqa2021} and STAR \citep{star2021} with temporal grounding data from TimeLens-100K \citep{timelens2025}, Charades-STA \citep{charadessta2017} and YouCook2. These include the training splits of NExT-QA, STAR, Charades-STA and YouCook2; all evaluations use held-out test splits or the TimeLens re-annotated test sets, which do not overlap with the training data. The prediction stream draws on descriptive video--language data that is already part of the instruction-tuning mixture, so adding the objective leaves the visual data unchanged. The default source is temporally grounded descriptions: each sentence--span pair enters the prediction stream about 1.5 times over training (Table~\ref{tab:hparams}) and remains in the mixture in its text form, which is what the SFT baseline sees. The caption source of Section~\ref{sec:rq5} consists of ordinary video--caption pairs from LLaVA-Video-178K \citep{llavavideo2024}; the removed span is a contiguous window covering one quarter of the video at a uniformly random start, and the caption describes the whole video.

\section{Analyses of the Gain}
\label{app:analyses}
\paragraph{Question types.} Table~\ref{tab:category} breaks STAR down into its Prediction and Sequence questions at the three scales. The objective improves both types at every scale.

\begin{table}[H]
\centering
\small
\caption{\textbf{STAR accuracy by question type} (\%; Prediction: 624 questions, Sequence: 3,586 questions).}
\label{tab:category}
{\color{black}\begin{tabular}{lccc|ccc}
\toprule
& \multicolumn{3}{c|}{Prediction} & \multicolumn{3}{c}{Sequence} \\
\cmidrule(lr){2-4}\cmidrule(lr){5-7}
Scale & Base+SFT & Base+SFT+\predarm{} & Gain & Base+SFT & Base+SFT+\predarm{} & Gain \\
\midrule
0.8B & 67.15 & 69.55 & \textcolor{gaincol}{$+$2.40} & 73.70 & 76.35 & \textcolor{gaincol}{$+$2.65} \\
2B & 71.79 & 72.92 & \textcolor{gaincol}{$+$1.12} & 77.97 & 79.87 & \textcolor{gaincol}{$+$1.90} \\
4B & 66.83 & 71.63 & \textcolor{gaincol}{$+$4.81} & 76.27 & 77.38 & \textcolor{gaincol}{$+$1.12} \\
\bottomrule
\end{tabular}}
\end{table}

\paragraph{Clips and inputs.} The analyses of Section~\ref{sec:why} use 300 clips drawn with a fixed seed from the TimeLens test split of Charades-STA, at most two per video, and the checkpoints of Tables~\ref{tab:main} and~\ref{tab:targets}. Inputs are built exactly as in our evaluation pipeline (2 frames per second, the chat template and the timestamp tokens of the processor), and all models receive identical inputs. Layers are numbered from 1; the read-out of the prediction objective is layer 12.

\paragraph{Preservation of visual structure (RSA).} With video-only input, we average the hidden states of the visual tokens within each one-second group, compute the cosine distances between all pairs of groups, and take the Spearman correlation of these distances with the same distances computed from the frozen merger output, separately for each clip; we report the mean over clips (representational similarity analysis). Table~\ref{tab:rsa_full} lists every model of Figure~\ref{fig:mech} at every third layer.

\begin{table}[H]
\centering
\small
\caption{\textbf{RSA with the input features at every third layer} (Qwen3.5-0.8B; the 300 clips of Section~\ref{sec:why}). Rows 4--9 are the models of Table~\ref{tab:targets}.}
\label{tab:rsa_full}
\setlength{\tabcolsep}{5pt}
{\color{black}\begin{tabular}{lcccccccc}
\toprule
Model & 3 & 6 & 9 & 12 & 15 & 18 & 21 & 24 \\
\midrule
{\color{black!60}Base (released)} & \hcellc{indigocol}{13}{0.821} & \hcellc{indigocol}{5}{0.761} & \hcellc{indigocol}{19}{0.722} & \hcellc{indigocol}{5}{0.716} & \hcellc{indigocol}{23}{0.722} & \hcellc{indigocol}{19}{0.763} & \hcellc{indigocol}{26}{0.775} & \hcellc{indigocol}{28}{0.829} \\
Base+SFT & \hcellc{indigocol}{17}{0.826} & \hcellc{indigocol}{10}{0.769} & \hcellc{indigocol}{15}{0.719} & 0.715 & \hcellc{indigocol}{6}{0.709} & \hcellc{indigocol}{15}{0.752} & \hcellc{indigocol}{13}{0.754} & \hcellc{indigocol}{17}{0.812} \\
Base+SFT+\predarm{} & \hcellc{indigocol}{4}{0.814} & \hcellc{indigocol}{10}{0.769} & 0.699 & \hcellc{indigocol}{10}{0.718} & \hcellc{indigocol}{28}{0.723} & \hcellc{indigocol}{29}{0.769} & \hcellc{indigocol}{30}{0.777} & \hcellc{indigocol}{23}{0.820} \\
\midrule
PRe & \hcellc{indigocol}{26}{0.835} & \hcellc{indigocol}{29}{0.784} & \hcellc{indigocol}{29}{0.741} & \hcellc{indigocol}{29}{0.734} & \hcellc{indigocol}{34}{0.743} & \hcellc{indigocol}{34}{0.786} & \hcellc{indigocol}{34}{0.798} & \hcellc{indigocol}{34}{0.869} \\
Next frame (Cambrian-S) & \hcellc{indigocol}{30}{0.836} & \hcellc{indigocol}{24}{0.779} & \hcellc{indigocol}{24}{0.725} & \hcellc{indigocol}{24}{0.732} & 0.708 & \hcellc{indigocol}{5}{0.721} & \hcellc{indigocol}{4}{0.731} & \hcellc{indigocol}{6}{0.739} \\
Masked video modelling (ST-LLM) & \hcellc{indigocol}{34}{0.848} & \hcellc{indigocol}{34}{0.806} & \hcellc{indigocol}{34}{0.750} & \hcellc{indigocol}{34}{0.737} & \hcellc{indigocol}{11}{0.712} & 0.661 & 0.621 & 0.584 \\
Removed span: another video's span & \hcellc{indigocol}{21}{0.829} & \hcellc{indigocol}{15}{0.774} & \hcellc{indigocol}{24}{0.725} & \hcellc{indigocol}{19}{0.725} & \hcellc{indigocol}{23}{0.722} & \hcellc{indigocol}{24}{0.764} & \hcellc{indigocol}{17}{0.766} & \hcellc{indigocol}{23}{0.820} \\
Removed span: description as text & 0.801 & 0.744 & \hcellc{indigocol}{10}{0.712} & 0.715 & \hcellc{indigocol}{11}{0.712} & \hcellc{indigocol}{10}{0.742} & \hcellc{indigocol}{8}{0.742} & \hcellc{indigocol}{11}{0.790} \\
Removed span: no description & \hcellc{indigocol}{8}{0.820} & \hcellc{indigocol}{19}{0.777} & \hcellc{indigocol}{5}{0.707} & \hcellc{indigocol}{15}{0.720} & \hcellc{indigocol}{17}{0.720} & \hcellc{indigocol}{19}{0.763} & \hcellc{indigocol}{21}{0.770} & \hcellc{indigocol}{23}{0.820} \\
 
\bottomrule
\end{tabular}}
\end{table}

\paragraph{Alignment of a description with its moment.} Given the full video and the grounding query, we average the hidden states of the description tokens and, for every one-second group, the hidden states of its visual tokens. The alignment is the cosine similarity of the description to the groups of the annotated moment minus its mean similarity to non-overlapping windows of the same length, at most five per clip; 270 of the 300 clips have such a window. The attention lift is computed in the full-attention layers of the hybrid backbone as the share of the attention from the description tokens to the visual tokens that falls on the annotated moment, divided by the moment's share of the visual tokens and averaged over heads, description tokens and clips, so that 1 means no preference. Table~\ref{tab:lift} reports both at the last layer.

\begin{table}[H]
\centering
\small
\caption{\textbf{Attention lift and alignment at the last layer} (Qwen3.5-0.8B; the 300 clips of Section~\ref{sec:why}; alignment $\times100$, Align in Table~\ref{tab:targets}).}
\label{tab:lift}
{\color{black}\begin{tabular}{lcc}
\toprule
Model & Attention lift & Alignment \\
\midrule
Base+SFT & \hcellc{indigocol}{14}{1.54} & \hcellc{indigocol}{29}{3.38} \\
Base+SFT+\predarm{} & \hcellc{indigocol}{34}{1.59} & \hcellc{indigocol}{34}{3.87} \\
\midrule
PRe & \hcellc{indigocol}{14}{1.54} & \hcellc{indigocol}{10}{1.88} \\
Next frame (Cambrian-S) & \hcellc{indigocol}{20}{1.56} & 0.20 \\
Masked video modelling (ST-LLM) & 1.23 & \hcellc{indigocol}{5}{0.21} \\
Removed span: another video's span & \hcellc{indigocol}{20}{1.56} & \hcellc{indigocol}{19}{2.94} \\
Removed span: description as text & \hcellc{indigocol}{7}{1.37} & \hcellc{indigocol}{15}{2.37} \\
Removed span: no description & \hcellc{indigocol}{27}{1.57} & \hcellc{indigocol}{24}{3.07} \\
 
\bottomrule
\end{tabular}}
\end{table}

\paragraph{Published objectives in our pipeline.} The three objectives of Table~\ref{tab:targets} are applied on the same prediction examples as ours, the full video with its description, with no span removed and no prediction token added; the language-modelling examples, the data order, the schedule, the number of steps and every setting of Table~\ref{tab:hparams} are unchanged, and the prediction heads are discarded after training. PRe \citep{pre2026}: at layer 12, the hidden state of every visual token passes through a two-layer MLP and is regressed onto the token's frozen merger output with a cosine loss, weight 0.5. Next-frame prediction \citep{cambrians2025}: at the last layer, each visual token of temporal group $t$ predicts, through a two-layer MLP, the merger output at the same position of group $t+1$, with a mean-squared-error plus cosine-distance loss, weight 0.1. Masked video modelling \citep{stllm2024}: about half of the visual tokens are dropped at random, and the last-layer outputs at the kept positions are matched, with a $2-2\cos$ loss, to the outputs of a forward pass without gradient on the full input, weight 1.0. We use the layer, head and weight each paper recommends and do not tune them.

\paragraph{Controls.} The shuffled-target control keeps the input, the prediction tokens, the description, the read-out and the loss of Base+SFT+\predarm{} and replaces the target by the frozen features of a span of the same length taken from another video with the same frame layout. The text-target control removes the same span and appends the same prediction tokens, but moves the description from the input to the output and trains it with cross-entropy, so the removed span is supervised through its description instead of its visual features. The baseline with matched text passes is Base+SFT trained on as many language-modelling passes as Base+SFT+\predarm{} (about 864K instead of 1.15M); the same baseline trained at 2B is also in Table~\ref{tab:targets}. All of them use the data, schedule and step count of Table~\ref{tab:hparams}.

\section{Variation across Runs}
\label{app:seeds}
Every number in Table~\ref{tab:main} comes from one training run per arm and scale. We therefore trained Base+SFT and Base+SFT+\predarm{} three times at each scale with different random seeds, everything else as in Table~\ref{tab:main}, and evaluated all four rows of the table in each campaign; the first run is the one reported in Table~\ref{tab:main}. Table~\ref{tab:seeds} gives the mean and standard deviation of each arm over the three runs and the paired difference with its 95\% confidence interval ($t$ distribution, 2 degrees of freedom): the difference is positive in every run on every benchmark, and every interval excludes zero. A trained model varies by at most 0.7 points on a benchmark and by less than 0.2 points on the nine-benchmark mean; the released checkpoints, evaluated once per campaign, vary by up to 1.5 points at 0.8B, so part of this spread is evaluation variation. At 4B, the three Base+SFT runs reach a mean grounding mIoU of 40.9 to 41.0, so its small gain over the released Base checkpoint on grounding (Table~\ref{tab:main}) is a property of the shared recipe rather than of one run.

\begin{table}[H]
\centering
\small
\caption{\textbf{Three independent runs per scale.} Mean $\pm$ standard deviation (\%) and paired gain with its 95\% confidence interval ($t$ distribution, 2 degrees of freedom). Run 1 and the test splits match Table~\ref{tab:main}.}
\label{tab:seeds}
\footnotesize
\setlength{\tabcolsep}{12pt}
\renewcommand{\arraystretch}{0.92}
{\color{black}\begin{tabular}{@{}lccc@{}}
\toprule
Benchmark & Base+SFT & +\predarm{} & $\Delta$ [95\% CI] \\
\midrule
\rowcolor{black!7}\multicolumn{4}{l}{\textbf{Qwen3.5-0.8B}}\\
MVBench & 57.0\,$\pm$\,0.2 & 59.8\,$\pm$\,0.4 & \textcolor{gaincol}{$+2.8$ [2.2, 3.3]} \\
TempCompass & 61.7\,$\pm$\,0.6 & 64.9\,$\pm$\,0.4 & \textcolor{gaincol}{$+3.1$ [2.4, 3.9]} \\
NExT-QA & 76.8\,$\pm$\,0.3 & 78.1\,$\pm$\,0.1 & \textcolor{gaincol}{$+1.3$ [0.4, 2.1]} \\
STAR & 68.9\,$\pm$\,0.3 & 72.1\,$\pm$\,0.7 & \textcolor{gaincol}{$+3.2$ [2.2, 4.3]} \\
Charades-STA & 45.2\,$\pm$\,0.3 & 48.5\,$\pm$\,0.3 & \textcolor{gaincol}{$+3.3$ [2.7, 3.9]} \\
YouCook2 & 53.0\,$\pm$\,0.7 & 54.8\,$\pm$\,0.5 & \textcolor{gaincol}{$+1.8$ [1.1, 2.5]} \\
ActivityNet & 41.7\,$\pm$\,0.3 & 44.5\,$\pm$\,0.3 & \textcolor{gaincol}{$+2.8$ [1.4, 4.2]} \\
QVHighlights & 54.0\,$\pm$\,0.4 & 57.4\,$\pm$\,0.3 & \textcolor{gaincol}{$+3.4$ [2.8, 3.9]} \\
HC-STVG & 22.7\,$\pm$\,0.3 & 26.2\,$\pm$\,0.3 & \textcolor{gaincol}{$+3.5$ [2.9, 4.1]} \\
\midrule
Understanding mean & 66.1\,$\pm$\,0.2 & 68.7\,$\pm$\,0.3 & \textcolor{gaincol}{$+2.60$ [2.18, 3.02]} \\
Grounding mean & 43.3\,$\pm$\,0.2 & 46.3\,$\pm$\,0.1 & \textcolor{gaincol}{$+2.95$ [2.61, 3.29]} \\
Nine-benchmark mean & 53.5\,$\pm$\,0.1 & 56.3\,$\pm$\,0.2 & \textcolor{gaincol}{$+2.79$ [2.42, 3.16]} \\
\midrule
\rowcolor{black!7}\multicolumn{4}{l}{\textbf{Qwen3.5-2B}}\\
MVBench & 61.7\,$\pm$\,0.1 & 64.9\,$\pm$\,0.1 & \textcolor{gaincol}{$+3.2$ [2.9, 3.5]} \\
TempCompass & 71.0\,$\pm$\,0.1 & 72.4\,$\pm$\,0.1 & \textcolor{gaincol}{$+1.4$ [1.4, 1.5]} \\
NExT-QA & 79.9\,$\pm$\,0.1 & 82.5\,$\pm$\,0.1 & \textcolor{gaincol}{$+2.6$ [2.2, 3.0]} \\
STAR & 74.0\,$\pm$\,0.1 & 76.5\,$\pm$\,0.1 & \textcolor{gaincol}{$+2.5$ [2.3, 2.8]} \\
Charades-STA & 47.7\,$\pm$\,0.2 & 52.7\,$\pm$\,0.3 & \textcolor{gaincol}{$+5.0$ [4.7, 5.3]} \\
YouCook2 & 57.1\,$\pm$\,0.4 & 62.3\,$\pm$\,0.3 & \textcolor{gaincol}{$+5.2$ [5.0, 5.4]} \\
ActivityNet & 48.6\,$\pm$\,0.1 & 50.5\,$\pm$\,0.1 & \textcolor{gaincol}{$+1.9$ [1.8, 1.9]} \\
QVHighlights & 56.5\,$\pm$\,0.3 & 59.3\,$\pm$\,0.2 & \textcolor{gaincol}{$+2.9$ [2.8, 3.0]} \\
HC-STVG & 23.4\,$\pm$\,0.1 & 25.5\,$\pm$\,0.1 & \textcolor{gaincol}{$+2.1$ [2.0, 2.3]} \\
\midrule
Understanding mean & 71.7\,$\pm$\,0.1 & 74.1\,$\pm$\,0.1 & \textcolor{gaincol}{$+2.44$ [2.35, 2.54]} \\
Grounding mean & 46.6\,$\pm$\,0.2 & 50.1\,$\pm$\,0.2 & \textcolor{gaincol}{$+3.42$ [3.36, 3.48]} \\
Nine-benchmark mean & 57.8\,$\pm$\,0.1 & 60.7\,$\pm$\,0.1 & \textcolor{gaincol}{$+2.99$ [2.92, 3.05]} \\
\midrule
\rowcolor{black!7}\multicolumn{4}{l}{\textbf{Qwen3.5-4B}}\\
MVBench & 67.8\,$\pm$\,0.1 & 70.5\,$\pm$\,0.1 & \textcolor{gaincol}{$+2.6$ [2.3, 3.0]} \\
TempCompass & 75.8\,$\pm$\,0.1 & 77.4\,$\pm$\,0.1 & \textcolor{gaincol}{$+1.6$ [1.3, 1.9]} \\
NExT-QA & 83.2\,$\pm$\,0.2 & 83.9\,$\pm$\,0.2 & \textcolor{gaincol}{$+0.7$ [0.3, 1.0]} \\
STAR & 72.1\,$\pm$\,0.1 & 74.4\,$\pm$\,0.2 & \textcolor{gaincol}{$+2.3$ [2.0, 2.6]} \\
Charades-STA & 42.3\,$\pm$\,0.3 & 44.6\,$\pm$\,0.4 & \textcolor{gaincol}{$+2.3$ [2.0, 2.6]} \\
YouCook2 & 49.8\,$\pm$\,0.0 & 50.5\,$\pm$\,0.1 & \textcolor{gaincol}{$+0.6$ [0.4, 0.9]} \\
ActivityNet & 39.7\,$\pm$\,0.1 & 49.2\,$\pm$\,0.2 & \textcolor{gaincol}{$+9.5$ [9.1, 9.8]} \\
QVHighlights & 52.3\,$\pm$\,0.0 & 59.2\,$\pm$\,0.2 & \textcolor{gaincol}{$+6.9$ [6.5, 7.2]} \\
HC-STVG & 20.5\,$\pm$\,0.2 & 26.1\,$\pm$\,0.2 & \textcolor{gaincol}{$+5.6$ [5.3, 6.0]} \\
\midrule
Understanding mean & 74.7\,$\pm$\,0.0 & 76.5\,$\pm$\,0.1 & \textcolor{gaincol}{$+1.79$ [1.50, 2.08]} \\
Grounding mean & 40.9\,$\pm$\,0.0 & 45.9\,$\pm$\,0.2 & \textcolor{gaincol}{$+4.98$ [4.68, 5.29]} \\
Nine-benchmark mean & 56.0\,$\pm$\,0.0 & 59.5\,$\pm$\,0.1 & \textcolor{gaincol}{$+3.56$ [3.27, 3.86]} \\
 
\bottomrule
\end{tabular}}
\end{table}

\end{document}